\documentclass[10pt,twocolumn,letterpaper]{article}

\usepackage{cvpr}              %

\usepackage{cuted} %

\usepackage{currfile} %

\usepackage{caption} %

\usepackage{xcolor}
\usepackage[normalem]{ulem}

\usepackage{soul}
\usepackage{cancel}

\usepackage{booktabs}
\usepackage{multirow}
\usepackage{graphicx}

\usepackage[table]{xcolor}
\usepackage{booktabs}
\usepackage{multirow}

\definecolor{bestgreen}{RGB}{218,241,220}
\definecolor{secondyellow}{RGB}{255,244,198}

\newcommand{\bestscore}[1]{\cellcolor{bestgreen}\textbf{#1}}
\newcommand{\secondscore}[1]{\cellcolor{secondyellow}#1}

\definecolor{cvprblue}{rgb}{0.21,0.49,0.74}
\usepackage[pagebackref,breaklinks,colorlinks,allcolors=cvprblue]{hyperref}

\def\confName{CVPR}
\def\confYear{2027}

\title{Coloring Plato's Cave: Generative Single-View 3D Reconstruction\\from RGB and Two-Bounce LiDAR\vspace{-4mm}}
\author{
\begin{tabular}[t]{@{}c@{}}
Eli Underwood$^{1*}$ \quad
Tzofi Klinghoffer$^{2*}$ \quad
Leslie M. Collins$^{1}$ \quad
Ramesh Raskar$^{2}$
\\[0.6em]
$^{1}$Duke University \qquad
$^{2}$Massachusetts Institute of Technology \qquad
\\[0.3em]
{\small \textit{Project Page: \href{https://platogrt.github.io}{\underline{https://platogrt.github.io}}}}
\end{tabular}
}

\begin{document}
\twocolumn[{%
\renewcommand\twocolumn[1][]{#1}%
\maketitle
\begin{center}
  \vspace{-8mm}
  \centering
  \captionsetup{type=figure}
  \includegraphics[width=0.90\textwidth]{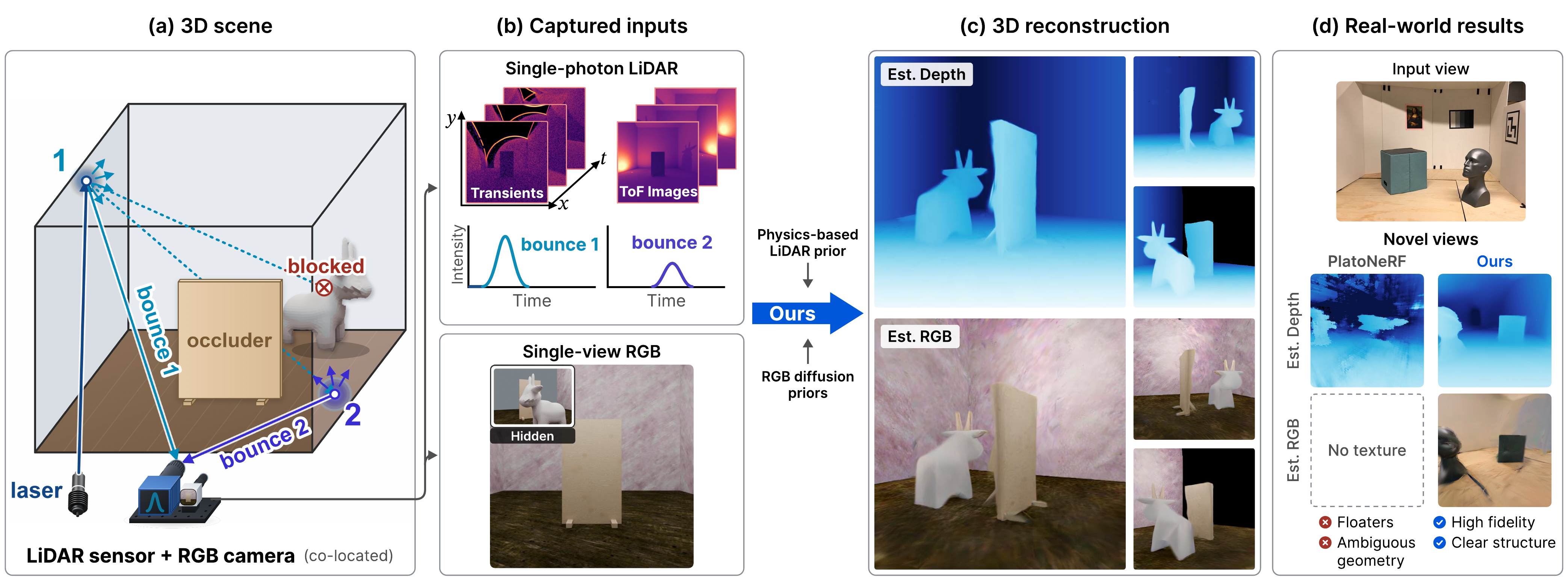}
  \captionof{figure}{We introduce \textbf{PlatoGRT.} \textbf{(a)} A laser illuminates visible scene points, producing indirect reflections and shadows that reveal occluded geometry. \textbf{(b)} A co-located LiDAR sensor and RGB camera capture time-of-flight (ToF) measurements and a single RGB image. \textbf{(c)} We combine LiDAR-constrained geometry with generative RGB priors to recover scene depth and texture, including occluded regions. \textbf{(d)} On real-world scenes, our method produces more accurate geometry than PlatoNeRF \cite{platonerf} and the ability to render textured novel views.}
  \label{fig:teaser}
\end{center}%
}]

\begingroup
\renewcommand{\thefootnote}{*}
\makeatletter
\renewcommand{\@makefntext}[1]{\noindent\@makefnmark\,#1}
\makeatother
\footnotetext{\scriptsize Equal contribution: EU led generative and TK led LiDAR reconstruction.}
\endgroup

\begin{abstract}

Occlusions make single-view 3D reconstruction fundamentally ambiguous: RGB-based generative models can synthesize plausible unseen content, but their novel views may lack photometric consistency and physical grounding. In contrast, LiDAR can exploit indirect light to constrain occluded geometry, yet reconstruction becomes underconstrained with sparse, noisy, or low-resolution measurements. We introduce Plato Gaussian Ray Tracing (PlatoGRT), which combines a single RGB image with co-located two-bounce LiDAR measurements to leverage their complementary strengths. We first reconstruct coarse geometry from two-bounce LiDAR measurements using 3D Gaussian ray tracing, then use this geometry to guide a video diffusion model for novel-view synthesis. LiDAR-derived geometry guides generation to be physically accurate, while visual priors synthesize plausible content where geometry is noisy or missing. A 3D cache improves photometric consistency across generated views, allowing these views to be used to refine geometry and texture the scene. The refined geometry, in turn, guides subsequent rounds of generation, progressively improving scene structure and appearance. Across synthetic and real-world scenes, PlatoGRT achieves up to 7.6 dB higher PSNR than RGB baselines and up to 47\% lower depth L1 error than LiDAR baselines.

\end{abstract}
\vspace{-1.5em}
\section{Introduction}
\label{sec:intro}

Reconstructing complete, textured 3D scenes from a single view
would greatly simplify scene digitization for virtual reality,
robotics, content creation, and beyond. However, a conventional
camera captures only visible surfaces, leaving the geometry and
texture of occluded regions unknown. Recent generative models
leverage learned visual priors to synthesize plausible novel views
and infer missing geometry and texture~\cite{wonderworld,viewcrafter,wu2024reconfusion}.
However, generated views may lack photometric consistency across
viewpoints, making reconstruction difficult.
Moreover, plausible generated content is not necessarily consistent
with the physical scene.

Two-bounce LiDAR offers complementary source of information by
providing geometric measurements of both visible and occluded
surfaces. A laser illuminates a point in the scene, and a
time-synchronized single-photon avalanche diode (SPAD) measures
the time of flight (ToF) of returning photons. These measurements
form \textit{transients}, histograms of photon arrivals over time
that capture both direct and indirect reflections of light.
While direct reflections reveal the depth of visible surfaces,
light that undergoes two reflections, referred to as
\textit{two-bounce light}, can reveal occluded
geometry~\cite{henley2020imaging,somasundaram2023role,platonerf,klinghoffer2025shootbounce3d}.
However, reconstructing geometry from these measurements becomes
underconstrained when transients are noisy or low-resolution, or
when only a limited number of illumination points are available.

Our key insight is that these limitations are complementary:
two-bounce LiDAR provides geometric constraints that
can guide generative novel-view synthesis, while generative
models provide visual priors that can resolve ambiguities in
reconstructed geometry. Specifically, LiDAR-derived geometry
provides depth guidance for generating novel RGB views, grounding
them in the physical scene. By encouraging consistency across
these generated views, we can then use them as additional
supervision to refine the geometry, including regions weakly
constrained by LiDAR measurements.
In this way, the generative prior not only recovers complete scene texture but, through the synthesis of consistent novel views, also fills in geometric information missing from the LiDAR measurements.

We present Plato Gaussian Ray Tracing (PlatoGRT), an approach
for reconstructing 3D scenes from a single
RGB image and co-located two-bounce LiDAR measurements (~\cref{fig:teaser}).
We first model two-bounce light paths using 3D Gaussian ray
tracing (3DGRT)~\cite{moenneloccoz20243d} to reconstruct initial
scene geometry from LiDAR measurements.
Depth maps rendered from this geometry, together with the input
RGB image, condition a pretrained video diffusion transformer
(DiT) to generate novel RGB views. These pixel-aligned depth
maps ground generation in the measured geometry, while the
generative prior fills in regions where geometry is missing. We introduce an autoregressively updated 3D
cache to improve photometric consistency across generated
views by grounding them in shared scene geometry.
The generated views then provide additional supervision
to the Gaussian representation, refining geometry and
recovering texture. The refined geometry, in turn, provides
improved depth guidance for subsequent rounds of generation,
enabling progressively more consistent views and further
refinement of scene geometry and texture.
Experiments on simulated and real-world scenes demonstrate
geometrically accurate, textured 3D reconstructions that
significantly outperform RGB-, depth-conditioned-, and
LiDAR-based baselines, particularly when LiDAR measurements are sparse, noisy, or low-resolution.

In summary, our contributions are:
\begin{enumerate}
\item \textbf{Physically Grounded Generative 3D:}
We introduce PlatoGRT, combining two-bounce LiDAR and video
diffusion to progressively refine geometry and synthesize
texture through physically grounded novel views.

\item \textbf{Two-Bounce Gaussian Ray Tracing:}
We model two-bounce light transport using 3DGRT, enabling
efficient single-view 3D Gaussian reconstruction from LiDAR.

\item \textbf{Consistent Novel-View Generation:}
We adapt a pretrained video DiT for geometry-guided synthesis,
introducing a depth-aware autoregressive 3D cache to improve photometric consistency
across generated views.

\item \textbf{Synthetic and Real-World Evaluation:}
We outperform RGB-, depth-conditioned, and LiDAR baselines in geometric and novel-view
quality,
particularly under noisy real-world LiDAR measurements.
\end{enumerate}

\section{Related Work}
\label{sec:related}

\noindent\textbf{3D Reconstruction from Single-Photon LiDAR.}
Two-bounce single-photon LiDAR measurements reveal occluded geometry through shadows in indirect light transport \cite{henley2020imaging,henley2022bounceflash,somasundaram2023role,platonerf,klinghoffer2025shootbounce3d}.
Most closely related, PlatoNeRF~\cite{platonerf} uses these measurements to optimize a NeRF from a single viewpoint, but does not recover appearance and struggles with sparse or noisy measurements.
More broadly, single-photon LiDAR has enabled depth reconstruction from direct returns \cite{mu2024towards,malik2023transient,callenberg2021low,jayasuriya2015depth,Huang2023nfl} and around-corner imaging from three-bounce light \cite{velten2012recovering,otoole2018confocal,lindell2019wavebased,kirmani2009looking,somasundaram2026imaging}.
Recent methods reconstruct scenes using neural fields \cite{luo2025transientangelo,malik2025neural,malik2024flying} or 3D Gaussian representations \cite{behari2025blurred,wu20253dgut}.
HOLI-1-to-3~\cite{shen2025holi1to3} combines RGB, depth, and three-bounce LiDAR with diffusion priors to reconstruct self-occluded surfaces of visible objects.
In contrast, PlatoGRT combines two-bounce LiDAR with generative priors to reconstruct textured, multi-object scenes, including fully hidden objects, from a single view.

\vspace{2mm}
\noindent\textbf{Video Diffusion.}
Recent video DiTs enable camera-controlled novel-view synthesis from one or few input images \cite{he2025cameractrl2,bahmani2025ac3d}.
ViewCrafter~\cite{viewcrafter} conditions generation on point-cloud renderings, while GEN3C~\cite{gen3c} maintains an autoregressively updated 3D cache and VMem~\cite{li2025vmem} uses geometry-indexed memory to improve consistency across views.
Other methods incorporate explicit geometric guidance: Diffusion as Shader~\cite{gu2025diffusion} conditions on 3D point trajectories, World-consistent Video Diffusion~\cite{zhang2025world} jointly models RGB and 3D coordinates, and StreetCrafter~\cite{yan2025streetcrafter} uses LiDAR point-cloud renderings. Unlike these methods, PlatoGRT conditions video generation on LiDAR measurements that reveal geometry occluded from the camera.

\vspace{2mm}
\noindent\textbf{Generative Priors for 3D Scene Reconstruction.}
Generative priors enable 3D reconstruction from sparse observations.
CAT3D~\cite{cat3d} and ReconX~\cite{reconx} synthesize novel views for reconstruction, while ReconFusion~\cite{wu2024reconfusion} regularizes NeRF optimization with diffusion priors.
LucidDreamer~\cite{luciddreamer} and WonderWorld~\cite{wonderworld} progressively generate and fuse novel content, while Lyra~\cite{bahmani2026lyra} distills video diffusion into an explicit Gaussian representation.
More closely, Scene Splatter~\cite{scenesplatter} and GenFusion~\cite{wu2025genfusion} alternate video generation with 3D optimization, while Taming Video Diffusion Prior~\cite{zhong2025taming} and G4Splat~\cite{ni2026g4splat} use geometric guidance to improve consistency and scene completion.
WorldStereo~\cite{worldstereo} uses geometric memory across viewpoints, while ArtiFixer~\cite{delutio2026artifixer} uses autoregressive diffusion to extend and refine under-observed regions. Unlike these methods, PlatoGRT leverages two-bounce LiDAR measurements to constrain hidden geometry throughout reconstruction, while using diffusion to recover texture and refine geometry.

\begin{figure}[t]
  \centering
  \includegraphics[width=0.9\linewidth]{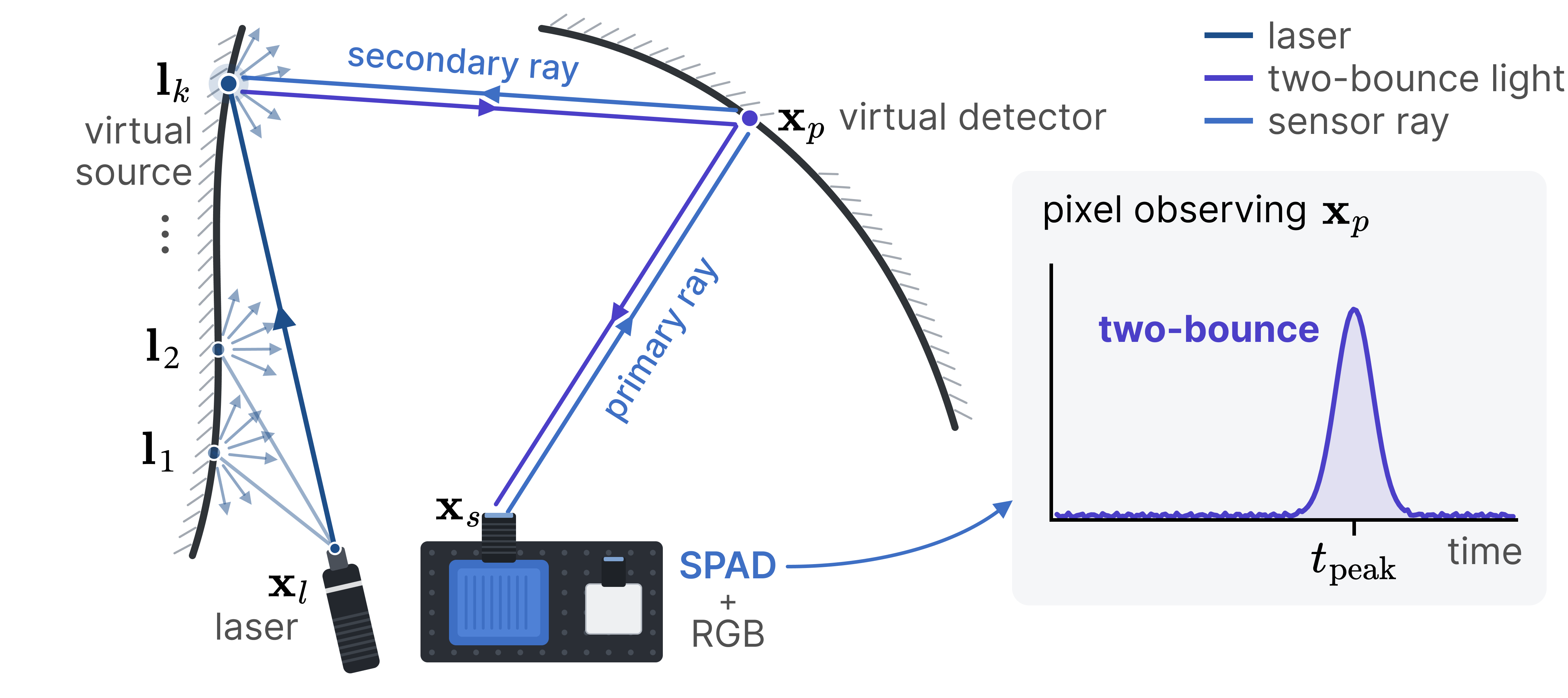}
  \caption{\textbf{Two-bounce LiDAR.} A pulsed laser at
    $\mathbf{x}_l$ illuminates scene points $\mathbf{l}_k$,
    each acting as a virtual source. A SPAD at $\mathbf{x}_s$
    records photons scattered from $\mathbf{l}_k$ via scene
    points $\mathbf{x}_p$. The resulting two-bounce path
    $\mathbf{x}_l \rightarrow \mathbf{l}_k \rightarrow
    \mathbf{x}_p \rightarrow \mathbf{x}_s$ constrains scene
    depth through its arrival time. The absence of a return
    provides visibility constraints when
    $\mathbf{x}_p$ is shadowed from $\mathbf{l}_k$.}
  \label{fig:two_bounce}
  \vspace{-4mm}
\end{figure}

\begin{figure*}[t]
  \centering
  \includegraphics[width=0.9\textwidth]{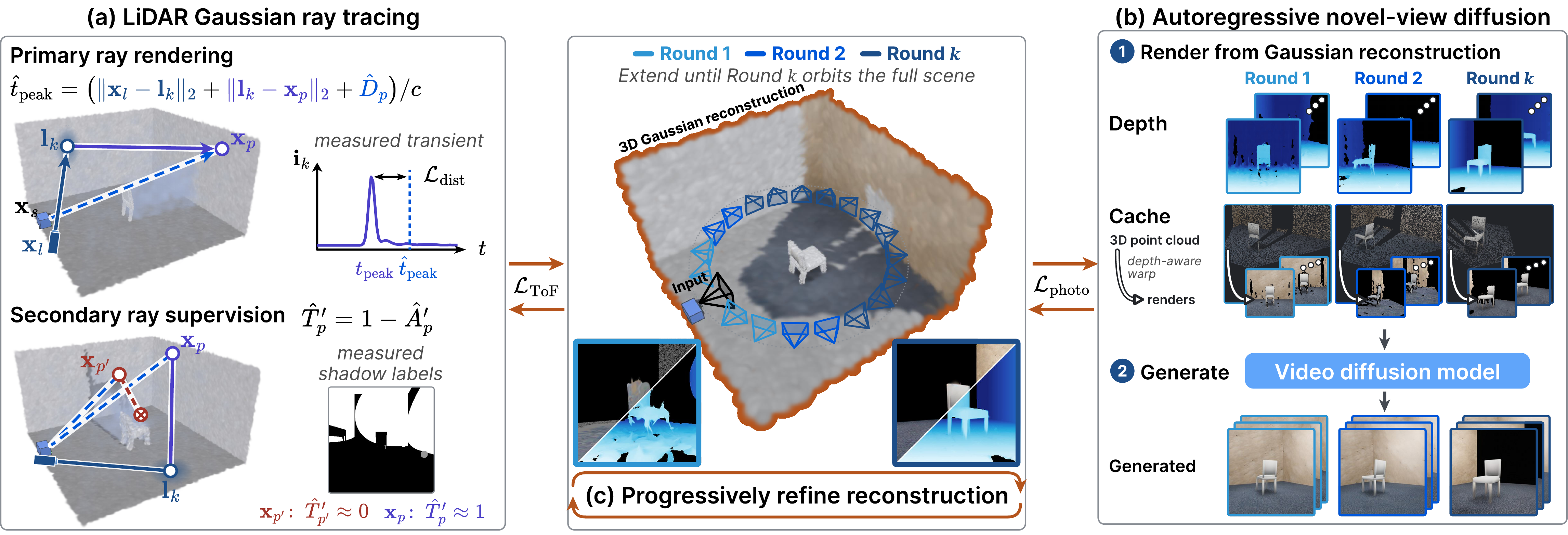}
  \caption{\textbf{Method.} PlatoGRT reconstructs a textured 3D scene from a single RGB image and two-bounce lidar, represented with 3D Gaussians.
  \textbf{(a)} Primary and secondary rays rendered from the Gaussians are supervised with measured two-bounce arrival times and shadows to carve out visible and occluded geometry (Sec.~\ref{sec:lidar}).
  \textbf{(b)} A video diffusion model then generates views along an orbit around the input camera, one round at a time, and these views are distilled back into the Gaussians to improve geometry photometric consistency (Sec.~\ref{sec:distill}).
  \textbf{(c)} Finally, we refine the full set of RGB predictions and distill them back into the 3D reconstruction (Sec.~\ref{sec:refine}).}
  \label{fig:method}
  \vspace{-4mm}
\end{figure*}

\section{Preliminaries}

\noindent\textbf{Experimental Setup.} Our setup consists of a co-located SPAD sensor and RGB
camera at $\mathbf{x}_s$, together with a pulsed laser
at $\mathbf{x}_l$ (Fig.~\ref{fig:two_bounce}). The camera
captures a single RGB image $\mathbf{i}^c$, while the
laser sequentially illuminates $K$ known scene points
$\mathcal{A}=\{\mathbf{l}_1,\ldots,\mathbf{l}_K\}$.
For each illumination point $\mathbf{l}_k$, the SPAD
records a time-resolved image $\mathbf{i}_k$, yielding
measurements $\mathcal{I}=\{\mathbf{i}_1,\ldots,\mathbf{i}_K\}$.
One-bounce light travels along
$\mathbf{x}_l\rightarrow\mathbf{l}_k\rightarrow\mathbf{x}_s$,
while two-bounce light undergoes an additional reflection
at a scene point $\mathbf{x}_p$ before reaching the SPAD.
Thus, $\mathbf{l}_k$ and $\mathbf{x}_p$ act as a virtual source and detector.

\vspace{2mm}
\noindent\textbf{Transient and Shadow Measurements.} Each transient image
$\mathbf{i}_k\in\mathbb{R}^{N_u\times N_v\times N_t}$
contains a photon-arrival histogram at every SPAD pixel,
where $N_u,N_v$ are the spatial dimensions and $N_t$
is the number of temporal bins. The pixel observing
$\mathbf{l}_k$ primarily records one-bounce light,
while other pixels may record two-bounce returns.
For a two-bounce return from scene point $\mathbf{x}_p$,
the arrival time $t_{\mathrm{peak}}$ satisfies
\begin{equation}
\begin{aligned}
t_{\mathrm{peak}}
&= \frac{
\|\mathbf{x}_l - \mathbf{l}_k\|_2
+ \|\mathbf{l}_k - \mathbf{x}_p\|_2
+ \|\mathbf{x}_p - \mathbf{x}_s\|_2
}{c}
\end{aligned}
\end{equation}
where $c$ is the speed of light, and the terms in the numerator are the distances from the laser to the virtual source, from the virtual source to the scene point, and from the scene point to the SPAD, respectively.

When the path between $\mathbf{l}_k$ and $\mathbf{x}_p$
is unobstructed, the two-bounce photon arrival time
constrains the depth of $\mathbf{x}_p$, since
$\mathbf{l}_k$ can be determined from first-bounce
measurements. If an opaque surface blocks
this path, a shadow is produced that reveals the
occluder's silhouette from the virtual source's
viewpoint. We approximate each virtual source as a
point source and neglect diffraction and soft shadows.
However, these silhouette constraints alone cannot
uniquely determine the occluder's complete 3D shape.

\vspace{2mm}
\noindent\textbf{Video DiTs.} 
Depth-conditioned video DiTs synthesize temporally coherent RGB sequences from an RGB image and a sequence of target-view depth maps. However, inaccurate LiDAR-derived depths can degrade generation, while temporal coherence alone does not guarantee consistent geometry and appearance across distant viewpoints.

\vspace{2mm}
\noindent\textbf{Problem Statement.}
Given a single RGB image and SPAD transients acquired by scanning a laser over the scene from a fixed viewpoint, our goal is to produce a complete 3D scene reconstruction with texture, including in regions not directly observed by the camera. We combine two-bounce LiDAR measurements with generative video priors to recover plausible appearance and refine underconstrained geometry, while preserving consistency with LiDAR transients.

\section{Method}
\label{sec:method}
Our method consists of three steps. First, we reconstruct
scene geometry from two-bounce LiDAR measurements, which
constrain both visible and occluded surfaces
(Sec.~\ref{sec:lidar}). Although this initial reconstruction
may be incomplete or inaccurate, it provides geometric
guidance for a depth-conditioned video diffusion model
(Sec.~\ref{sec:depth_conditioning}). Second, we use this model to
synthesize novel RGB views, conditioned on rendered depth
maps and an observed RGB image. Finally, we optimize
PlatoGRT using the generated views, the observed RGB image,
and the original LiDAR measurements, recovering appearance
and refining underconstrained geometry
(Sec.~\ref{sec:distill}). We alternate generation and
reconstruction, using refined geometry to guide subsequent
view synthesis. An overview is shown in Fig.~\ref{fig:method}.

\subsection{Gaussian Reconstruction with LiDAR \& RGB}

We introduce Plato Gaussian Ray Tracing (PlatoGRT),
a shared 3D Gaussian representation for scene geometry
and appearance, optimized with LiDAR and RGB supervision.
Building on 3DGRT, PlatoGRT efficiently renders camera views and secondary light paths, making  our progressive reconstruction approach computationally practical.

\vspace{2mm}
\refstepcounter{subsubsection}
\noindent\textbf{Two-bounce LiDAR Supervision.}
\label{sec:lidar}
PlatoNeRF~\cite{platonerf} reconstructs scene geometry,
including occluded regions, by sampling two-bounce light
paths through a NeRF. We follow its two-bounce supervision
but replace the NeRF with an explicit 3D Gaussian
representation for efficient rendering. Following 3DGS \cite{kerbl20233d},
each Gaussian is parameterized by position, rotation,
scale, opacity, and spherical-harmonic color coefficients.
Unlike conventional Gaussian splatting, two-bounce LiDAR
supervision requires evaluating depth and visibility along
arbitrary 3D rays. We therefore adopt 3DGRT, which traces
rays through Gaussian primitives and accumulates opacity
in depth order.

\vspace{2mm}
\noindent\textit{Two-Bounce Ray Tracing.}
For each SPAD pixel $p$ with unit viewing direction
$\mathbf{d}_p$, 3DGRT traces a primary ray from sensor
position $\mathbf{x}_s$ and composites intersected
Gaussians to estimate depth and surface position:
\begin{equation}
\label{eq:primary}
\hat{D}_p = \sum_i T_{p,i}\alpha_{p,i}t_{p,i},
\quad
\hat{\mathbf{x}}_p = \mathbf{x}_s+\hat{D}_p\mathbf{d}_p.
\end{equation}
where $t_{p,i}$ and $\alpha_{p,i}$ denote Gaussian depth
and opacity, and $T_{p,i}=\prod_{j<i}(1-\alpha_{p,j})$
is the accumulated transmittance.
For laser position $\mathbf{x}_l$ and illumination
point $\mathbf{l}_k$, the predicted two-bounce
path length is
\begin{equation}
\label{eq:path}
\hat{\tau}_{k,p} =
\|\mathbf{x}_l-\mathbf{l}_k\|_2
+\|\mathbf{l}_k-\hat{\mathbf{x}}_p\|_2+\hat{D}_p.
\end{equation}
We also trace a secondary ray from $\hat{\mathbf{x}}_p$
to $\mathbf{l}_k$, computing its transmittance
$\hat{T}'_{k,p}=\prod_i(1-\alpha'_{k,p,i})$,
where $\alpha'_{k,p,i}$ denotes Gaussian opacity
along this ray. Low transmittance indicates shadowing
by intervening geometry.

\vspace{2mm}
\noindent\textit{Supervision.}
From measured transients, we extract two-bounce
path lengths $\tau_{k,p}=ct_{\mathrm{peak},k,p}$,
where $c$ is the speed of light and
$t_{\mathrm{peak},k,p}$ is the measured arrival time.
We also obtain binary shadows labels
$m_{k,p}\in\{0,1\}$, where $0$ indicates shadow. Let $\mathcal{P}_b=\{(k,p):m_{k,p}=b\}$.
We optimize
\begin{equation}
\label{eq:tof_loss}
\begin{aligned}
\mathcal{L}_{\mathrm{dist}}
&=\frac{1}{|\mathcal{P}_1|}
\sum_{(k,p)\in\mathcal{P}_1}
(\hat{\tau}_{k,p}-\tau_{k,p})^2,\\
\mathcal{L}_{\mathrm{shadow}}
&=\sum_{b\in\{0,1\}}
\frac{w_b}{|\mathcal{P}_b|}
\sum_{(k,p)\in\mathcal{P}_b}
(\hat{T}'_{k,p}-b)^2,\\
\mathcal{L}_{\mathrm{ToF}}
&=\lambda_d\mathcal{L}_{\mathrm{dist}}
+\mathcal{L}_{\mathrm{shadow}}.
\end{aligned}
\end{equation}
Here, $w_b$ weights shadowed and illuminated regions,
and $\lambda_d$ controls the distance-loss weight.
Additional implementation details are provided
in supp. Sec. \ref{sec:supp-reconstruction}.

\vspace{2mm}

\refstepcounter{subsubsection}
\noindent\textbf{RGB Supervision.}
\label{sec:distill}
We complement two-bounce LiDAR supervision with the
observed RGB image and novel views synthesized by
the depth-conditioned video DiT
(Sec.~\ref{sec:controlnet}). For each observed or
generated view, we render color, depth, and accumulated
opacity from the Gaussian representation.
Given an image patch $\Pi$, let $I$ denote its target
RGB colors, and $\hat{\mathbf{C}}$, $\hat{D}$,
and $\hat{A}$ the corresponding rendered color,
depth, and accumulated opacity. We optimize
\begin{equation}
\begin{aligned}
\mathcal{L}_{\mathrm{photo}}(\Pi)
={}&\|\hat{\mathbf{C}}-I\|_2^2
+\lambda_{\mathrm{lp}}\operatorname{LPIPS}(\hat{\mathbf{C}},I)\\
&+\lambda_{\mathrm{m}}\bigl(1-\rho(1/\hat{D},M)\bigr)
+\lambda_{\mathrm{o}}H(\hat{A}),
\end{aligned}
\label{eq:photo}
\end{equation}
Here, $M$ is the relative inverse-depth estimate
predicted by Depth Anything V2 (DAV2) \cite{yang2024depthanythingv2} for the target image,
$\rho$ denotes Pearson correlation, and $H$ is binary
entropy.

Photometric supervision can introduce low-opacity floaters
or distort geometry while maintaining a low ToF loss.
We therefore use correlation-based depth
regularization~\cite{zhu2024fsgs}, aligning rendered
inverse depth with monocular estimates from DAV2. Unlike enforcing consistency with the
initial LiDAR reconstruction, this allows RGB supervision
to refine inaccurate geometry while discouraging
photometric overfitting. Following DVGO~\cite{Sun_2022_CVPR},
we also penalize opacity entropy to discourage
semi-transparent surfaces.

After initializing PlatoGRT from LiDAR measurements,
we jointly optimize geometry and appearance using
the observed and diffusion-generated RGB views, while
retaining the original LiDAR supervision:
\begin{equation}
\begin{aligned}
\mathcal{L}=
\mathcal{L}_{\mathrm{ToF}}
+\mathcal{L}_{\mathrm{photo}}(\Pi_{\mathrm{obs}})
+\mathcal{L}_{\mathrm{photo}}(\Pi_{\mathrm{gen}})
+\mathcal{L}_{\mathrm{reg}},
\end{aligned}
\label{eq:total_loss}
\end{equation}
Here, $\Pi_{\mathrm{obs}}$ and $\Pi_{\mathrm{gen}}$
denote patches from the observed and generated views,
respectively. The geometric regularizer $\mathcal{L}_{\mathrm{reg}}$
constrains Gaussian scale, anisotropy, and orientation
to discourage surface thickening during RGB distillation.

\subsection{LiDAR-Guided Novel-View Diffusion}
\label{sec:controlnet}

We alternate between novel-view generation and Gaussian
reconstruction in iterations we call \emph{rounds}.
The DiTs are trained offline and remain fixed
during reconstruction. In each round, depth maps rendered
from PlatoGRT guide novel-view generation, and the
generated images are distilled back into PlatoGRT to
refine geometry.

\refstepcounter{subsubsection}
\vspace{2mm}
\noindent\textbf{Depth Conditioning.}
\label{sec:depth_conditioning}
We adapt a latent video DiT for novel-view
synthesis, conditioned on an RGB anchor image and a
sequence of depth maps. Given an anchor image
$\mathbf{I}_a$ at viewpoint $a$ and depth maps
$\{\hat{D}_f\}_{f\in\mathcal{V}}$ rendered from PlatoGRT
at target viewpoints $\mathcal{V}$, the model generates
RGB images $\{\tilde{\mathbf{I}}_f\}_{f\in\mathcal{V}}$.
The anchor guides appearance, while the depth maps
provide geometric constraints.

Because real two-bounce LiDAR reconstructions are often
incomplete or inaccurate, DiTs trained on
clean depth maps may struggle with their renderings.
We therefore fine-tune the model using clean RGB videos
paired with noisy depth maps from undertrained 3DGS
reconstructions of synthetic indoor scenes. This approach exposes
the model to missing and inaccurate geometry during
training, improving its robustness to imperfect depth at test time. 

\vspace{2mm}
\noindent\textbf{Visibility-Aware Appearance Conditioning.}
Depth conditioning provides geometric guidance but does
not guarantee appearance consistency across viewpoints.
In particular, video DiTs may interpret
viewpoint-dependent depth changes as object motion,
introducing texture drift in static scenes. Inspired by
Gen3C~\cite{gen3c}, we introduce a geometry-grounded 3D
appearance cache that propagates anchor-view colors to
corresponding points in novel views.

For each novel view, we back-project its pixels into 3D using their rendered depths and reproject them into the anchor image to identify corresponding colors. We transfer these colors only where their projected depths agree with the anchor-view depth within a threshold $\epsilon$, ensuring visibility in both views. Each resulting warped image $\mathbf{W}_f$ preserves anchor appearance in visible regions while leaving unseen regions for diffusion to synthesize. Unlike existing 3D cache approaches~\cite{gen3c, viewcrafter}, we use physically grounded depths to establish correspondences and verify visibility.

The warped sequence $\{\mathbf{W}_f\}_{f\in\mathcal{V}}$
provides additional appearance conditioning during
training and generation. After each reconstruction
round, we update the cache using the refined PlatoGRT
geometry, improving appearance correspondences in
subsequent rounds. 

\vspace{2mm}
\noindent\textbf{Short-Arm Autoregressive Generation.}
We divide the camera orbit into short, overlapping sequences called \emph{arms}. Each round may contain multiple arms, with the first arm anchored to the observed RGB image $\mathbf{i}^c$ and subsequent arms anchored to the final generated frame of the preceding arm. We keep the anchor latent fixed during denoising, preserving an appearance reference. Short arms limit view changes from the anchor and restrict bidirectional temporal attention to nearby views, reducing appearance drift.

In reconstruction round \(r\), we regenerate the arms from the preceding \(r-1\) rounds using updated depth maps from PlatoGRT, then extend the orbit with additional arms. The regenerated arm-boundary frames provide updated appearance anchors for subsequent arms. We distill the resulting generated views into PlatoGRT using Eq.~\ref{eq:total_loss}, refining geometry and appearance while retaining the original LiDAR and RGB supervision. The updated reconstruction then provides improved depth conditioning for the next round.

\vspace{2mm}
\refstepcounter{subsubsection}

\vspace{2mm}
\noindent\textbf{Final Appearance Refinement.}
\label{sec:refine}
Although short-arm generation improves local consistency,
appearance drift can accumulate across arms, producing
blurred textures during PlatoGRT training. To address this,
we train a separate video DiT offline to
refine full-orbit sequences. Unlike the arm generator,
which synthesizes appearance from sparse anchor views,
the refinement model is conditioned on dense RGB and
depth sequences rendered from a shared 3D reconstruction. We train the refinement model on caches derived from
first-stage generation rollouts, exposing it to the
appearance artifacts encountered during reconstruction.
Although these renderings may contain blurred textures,
they remain geometrically consistent across viewpoints,
supporting appearance refinement. After completing all reconstruction rounds, we render RGB images
$\{\hat{\mathbf{I}}_f\}_{f=1}^{F}$
and depth maps $\{\hat{D}_f\}_{f=1}^{F}$ from PlatoGRT
across the full orbit. These renderings condition the
refinement model, which jointly generates refined views
across the orbit rather than in separate arms. Finally,
we distill the refined images back into PlatoGRT, further improving
texture fidelity and geometry.

\begin{table*}[t]
\centering
\caption{
\textbf{NVS comparison on the simulated benchmark.}
We evaluate against RGB-only baselines and depth-conditioned Wan2.1 Video using 99 target views per scene.
Wan2.1 Video receives depth from our ToF-only reconstruction. Ours reconstructs a complete, textured 3D scene.
Our method achieves the best PSNR, MS-SSIM, and LPIPS across all scenes.
{\setlength{\fboxsep}{1pt}%
\colorbox{bestgreen}{\textbf{Best}}};
{\setlength{\fboxsep}{1pt}%
\colorbox{secondyellow}{second-best}}.
}
\scriptsize
\setlength{\tabcolsep}{3.5pt}
\renewcommand{\arraystretch}{0.95}
\begin{tabular}{lcccccc@{\hspace{6pt}}cccccc@{\hspace{6pt}}cccccc}
\toprule
& \multicolumn{6}{c}{\textbf{PSNR} $\uparrow$}
& \multicolumn{6}{c}{\textbf{MS-SSIM} $\uparrow$}
& \multicolumn{6}{c}{\textbf{LPIPS} $\downarrow$} \\
\cmidrule(lr){2-7}
\cmidrule(lr){8-13}
\cmidrule(l){14-19}
Method
& Desk & Comp. & Cab. & Snail & Bunny & Cow
& Desk & Comp. & Cab. & Snail & Bunny & Cow
& Desk & Comp. & Cab. & Snail & Bunny & Cow \\
\midrule

CameraCtrl
& 14.96 & 16.04 & 10.83 & 12.10 & 12.22 & 11.15
& \secondscore{0.520} & 0.592 & 0.364 & 0.472 & 0.485 & 0.440
& 0.579 & 0.529 & 0.682 & 0.636 & 0.623 & 0.669 \\

CamI2V
& 14.37 & 12.76 & 11.40 & 10.42 & 10.15 & 13.59
& 0.427 & 0.333 & 0.356 & 0.323 & 0.349 & 0.447
& 0.539 & 0.635 & 0.650 & 0.690 & 0.654 & 0.672 \\

ViewCrafter
& 14.28 & 13.06 & 11.08 & 11.49 & 10.25 & 12.54
& 0.480 & 0.321 & 0.359 & 0.269 & 0.293 & 0.314
& 0.503 & 0.571 & 0.595 & 0.620 & 0.617 & 0.638 \\

SEVA
& 11.21 & 9.56 & \secondscore{15.61} & 12.29 & 10.04 & 11.93
& 0.253 & 0.244 & \secondscore{0.473} & 0.281 & 0.277 & 0.291
& 0.547 & 0.656 & \secondscore{0.415} & 0.514 & 0.550 & 0.593 \\

Scene Splatter
& 12.30 & 13.55 & 9.31 & 10.26 & 10.53 & 11.77
& 0.313 & 0.347 & 0.222 & 0.291 & 0.327 & 0.310
& 0.626 & 0.573 & 0.712 & 0.678 & 0.643 & 0.673 \\

GEN3C
& \secondscore{16.35} & \secondscore{17.95} & 13.99
& 14.95 & \secondscore{14.01} & \secondscore{17.10}
& 0.491 & \secondscore{0.612} & 0.455
& 0.480 & 0.460 & \secondscore{0.559}
& 0.463 & 0.431 & 0.477 & 0.459 & 0.476 & 0.463 \\

WorldStereo
& 14.76 & 13.72 & 13.19 & 11.93 & 12.40 & 11.62
& 0.483 & 0.481 & 0.406 & 0.288 & 0.345 & 0.300
& \secondscore{0.427} & 0.495 & 0.498 & 0.505 & 0.461 & 0.572 \\

Wan2.1 Video
& 14.41 & 16.00 & 15.39 & \secondscore{16.74} & 13.73 & 16.47
& 0.442 & 0.564 & 0.457
& \secondscore{0.563} & \secondscore{0.588} & 0.514
& 0.477 & \secondscore{0.418} & 0.490
& \secondscore{0.389} & \secondscore{0.420} & \secondscore{0.416} \\

\midrule
\textbf{Ours}
& \bestscore{20.94} & \bestscore{19.30}
& \bestscore{19.04} & \bestscore{20.38}
& \bestscore{21.65} & \bestscore{21.81}
& \bestscore{0.672} & \bestscore{0.762}
& \bestscore{0.644} & \bestscore{0.688}
& \bestscore{0.724} & \bestscore{0.657}
& \bestscore{0.370} & \bestscore{0.306}
& \bestscore{0.365} & \bestscore{0.356}
& \bestscore{0.349} & \bestscore{0.383} \\
\bottomrule

\end{tabular}

\label{tab:nvs_table}
\vspace{-4mm}
\end{table*}
\section{Experiments}
\label{sec:experiments}

\subsection{Experimental Setup}
\noindent\textbf{Datasets.}
We train our model in simulation and evaluate using both simulated and real-world scenes. Given the limited availability of datasets for two-bounce LiDAR reconstruction, evaluation on a small number of scenes is standard in this setting; for comparison, PlatoNeRF evaluates on four simulated scenes and one real-world capture.

\textit{Simulation.} We fine-tune our DiTs on 5,400 procedurally generated indoor scenes containing furniture, geometric primitives, and everyday household objects from ShapeNet~\cite{chang2015shapenet} and Replica~\cite{straub2019replica}, with randomized layouts to ensure diversity. Noisy depth conditioning comes from underfitted 3DGS reconstructions from each scene. We evaluate 3D reconstruction on six simulated scenes, shown in Fig.~\ref{fig:sim_rgb}. Each input consist of LiDAR measurements (24--32 illumination points, a $512 \times 512$-pixel SPAD sensor, and 128~ps temporal resolution) and a single reference RGB view. We evaluate RGB on 99 novel views (excluding the reference) and depth on all 100 views. Five scenes contain fully occluded objects, three of which are outside our DiT fine-tuning distribution.

\textit{Real-World.} We additionally evaluate on two real-world captures from SB3D~\cite{klinghoffer2025shootbounce3d} and PlatoNeRF, referred to as \emph{Geometric} and \emph{Mannequin}, respectively. Both use 16 illumination points, with SPAD resolutions of $256 \times 256$ and $200 \times 200$ pixels and temporal resolutions of 128 and 32~ps, respectively. Neither provides ground-truth novel-view RGB images, so appearance is evaluated qualitatively. Geometric provides ground-truth geometry for quantitative evaluation (see supp. Sec. \ref{sec:gt_geometric_scene}), whereas Mannequin does not.

\vspace{2mm}
\noindent\textbf{Baselines \& Metrics.}
For NVS, we compare against seven RGB-only methods (CameraCtrl \cite{he2025cameractrl}, CamI2V \cite{zheng2024cami2v}, ViewCrafter \cite{viewcrafter}, SEVA \cite{zhou2025stable}, Scene Splatter \cite{scenesplatter}, GEN3C \cite{gen3c}, WorldStereo \cite{worldstereo}) and a depth-conditioned baseline (Wan2.1 Video \cite{wan2025wan}). We evaluate appearance on 99 held-out views using PSNR, MS-SSIM, and LPIPS. For geometry, we compare with PlatoNeRF \cite{platonerf} using identical LiDAR data. We report mean L1 depth error and PSNR across all views, restricted to GT pixels within the SPAD frustum.

\subsection{Results}

\begin{figure}[t]
  \centering
  \includegraphics[width=\columnwidth]{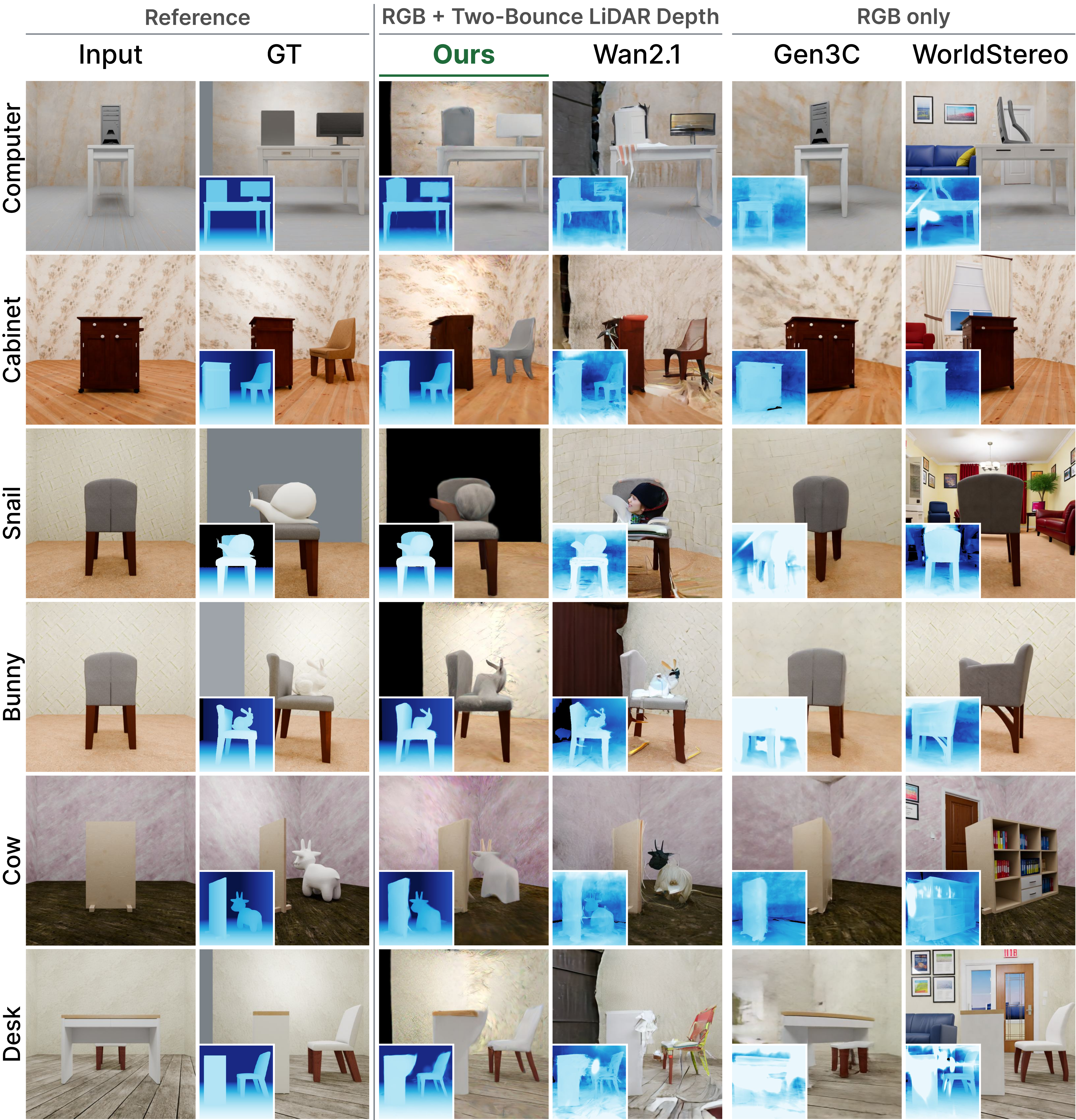}
\caption{
\textbf{Qualitative NVS comparison on the simulated benchmark.}
We show the input RGB image, a GT novel view, and predictions from our method and representative baselines. Unlike the RGB-only baselines, our method and depth-conditioned Wan2.1 leverage geometry recovered from two-bounce LiDAR measurements. For Wan2.1, GEN3C, and WorldStereo, RGB results are their direct predictions, while depth is rendered from 3DGRT scenes fitted to their full-orbit RGB predictions, as these methods do not natively reconstruct 3D scenes. Our method recovers more accurate scene structure and appearance, including fully hidden objects outside of our fine-tuning distribution.
}

  \label{fig:sim_rgb}
  \vspace{-8mm}
\end{figure}

\noindent\textbf{NVS Benchmark.}
Our method outperforms all RGB-only and depth-conditioned baselines on PSNR, MS-SSIM, and LPIPS across all six simulated scenes (Table~\ref{tab:nvs_table}). Notably, our method also outperforms the depth-conditioned baseline, which receives the same LiDAR-reconstructed depth at every view. While the baselines generate novel views, our results are rendered from a single textured 3D reconstruction. Qualitative comparisons in Fig.~\ref{fig:sim_rgb} further illustrate our ability to recover the appearance of fully hidden objects and maintain scene structure across novel viewpoints.

\vspace{2mm}
\noindent\textbf{Reconstructed Geometry.}
We next evaluate the geometry underlying our novel-view renderings against PlatoNeRF and a 3DGRT scene fitted from WorldStereo's RGB predictions (Table~\ref{tab:sim_depth}). Across all six scenes, including those containing fully occluded, OOD objects, our final textured reconstruction reduces mean L1 depth error from $0.05$--$0.09$\,m (PlatoNeRF) to $0.03$--$0.06$\,m, while consistently improving depth PSNR. Notably, our LiDAR-only reconstruction already outperforms PlatoNeRF on both metrics in five of six scenes, demonstrating the effectiveness of our geometric reconstruction even before generative RGB distillation. In addition to improved geometric accuracy, PlatoGRT enables substantially faster novel-view rendering: rendering 100 views takes approximately 16 s with PlatoGRT, compared to 88 min with PlatoNeRF, averaged across the simulated scenes (see supp. Sec. \ref{sec:additional_ablations} for train times).

On simulated scenes, dense, low-noise LiDAR measurements already yield accurate geometry, so RGB refinement achieves comparable depth accuracy in most cases (four of six scenes have tied L1 errors). While generative predictions can introduce small geometric deviations, particularly for occluded OOD objects, refinement substantially improves appearance while largely preserving geometry, and reduces depth error in some cases (e.g., Cabinet: $0.07\rightarrow0.04$,m). As shown below, RGB refinement becomes more valuable with noisy LiDAR measurements.

\begin{table}[t]
\centering
\caption{
\textbf{Quantitative depth metrics on simulated benchmark.}
We compare against WorldStereo and PlatoNeRF over 100 views per scene. PlatoNeRF and our method use identical ToF measurements and illumination configurations. ToF-only denotes reconstruction before RGB distillation; textured denotes the final reconstruction. We report mean L1 depth error (m) and depth PSNR (dB) over ground-truth surface pixels within the SPAD frustum.
{\setlength{\fboxsep}{1pt}%
\colorbox{bestgreen}{\textbf{Best}}};
{\setlength{\fboxsep}{1pt}%
\colorbox{secondyellow}{second-best}}.
Ties are determined at the reported precision.
}
\scriptsize
\setlength{\tabcolsep}{4pt}
\renewcommand{\arraystretch}{0.95}
\begin{tabular}{llcccc}
\toprule
& & & & \multicolumn{2}{c}{\textbf{Ours}} \\
\cmidrule(lr){5-6}
Scene & Metric & WorldStereo & PlatoNeRF & ToF-only & Textured \\
\midrule

\multirow{2}{*}{Desk}
& L1 mean (m) $\downarrow$
& 0.94 & 0.09 & \secondscore{0.07} & \bestscore{0.06} \\
& PSNR mean $\uparrow$
& 13.56 & 25.79 & \secondscore{26.68} & \bestscore{26.78} \\
\midrule

\multirow{2}{*}{Computer}
& L1 mean (m) $\downarrow$
& 1.40 & 0.07 & \bestscore{0.05} & \bestscore{0.05} \\
& PSNR mean $\uparrow$
& 11.19 & 26.49 & \bestscore{27.89} & \secondscore{27.27} \\
\midrule

\multirow{2}{*}{Cabinet}
& L1 mean (m) $\downarrow$
& 0.51 & \secondscore{0.07} & \secondscore{0.07} & \bestscore{0.04} \\
& PSNR mean $\uparrow$
& 15.56 & \secondscore{27.15} & 26.95 & \bestscore{28.80} \\
\midrule

\multirow{2}{*}{Snail}
& L1 mean (m) $\downarrow$
& 0.48 & 0.05 & \bestscore{0.03} & \bestscore{0.03} \\
& PSNR mean $\uparrow$
& 16.77 & 28.73 & \bestscore{32.36} & \secondscore{29.99} \\
\midrule

\multirow{2}{*}{Bunny}
& L1 mean (m) $\downarrow$
& 1.04 & 0.06 & \bestscore{0.03} & \bestscore{0.03} \\
& PSNR mean $\uparrow$
& 12.36 & 28.21 & \bestscore{31.53} & \secondscore{29.71} \\
\midrule

\multirow{2}{*}{Cow}
& L1 mean (m) $\downarrow$
& 0.67 & 0.07 & \bestscore{0.05} & \bestscore{0.05} \\
& PSNR mean $\uparrow$
& 14.80 & 28.16 & \bestscore{29.10} & \secondscore{28.18} \\
\bottomrule
\end{tabular}

\label{tab:sim_depth}
\end{table}

\begin{table}[t]
\centering
\caption{
\textbf{Real-world depth metrics on Geometric.}
We compare against PlatoNeRF using identical ToF measurements with 16 or 1 illumination points, evaluated over the full 100-view orbit and occluded half (frames 25--75). We report depth L1 (mm) and PSNR (dB) on GT surface pixels within the SPAD frustum. ToF-only denotes reconstruction before RGB refinement; refined denotes the final reconstruction. 
{\setlength{\fboxsep}{1pt}%
\colorbox{bestgreen}{\textbf{Best}}};
{\setlength{\fboxsep}{1pt}%
\colorbox{secondyellow}{second-best}}.
}
\scriptsize
\setlength{\tabcolsep}{2.5pt}
\renewcommand{\arraystretch}{0.95}

\begin{tabular}{lcccc}
\toprule
& \multicolumn{2}{c}{\textbf{16 illum. points}}
& \multicolumn{2}{c}{\textbf{1 illum. point}} \\
\cmidrule(lr){2-3}\cmidrule(lr){4-5}
Method
& L1 (mm) $\downarrow$ & PSNR (dB) $\uparrow$
& L1 (mm) $\downarrow$ & PSNR (dB) $\uparrow$ \\
\midrule

\multicolumn{5}{l}{\textit{Full orbit}} \\
PlatoNeRF
& 17.4 & 25.71
& \secondscore{25.8} & \secondscore{23.12} \\
Ours (ToF-only)
& \secondscore{16.5} & \bestscore{26.70}
& 39.3 & 22.29 \\
Ours (Refined)
& \bestscore{13.2} & \secondscore{26.46}
& \bestscore{20.6} & \bestscore{26.48} \\

\addlinespace[2pt]
\multicolumn{5}{l}{\textit{Occluded half}} \\
PlatoNeRF
& \secondscore{21.2} & 24.50
& \secondscore{36.9} & \secondscore{20.67} \\
Ours (ToF-only)
& 21.6 & \secondscore{25.15}
& 62.7 & 19.47 \\
Ours (Refined)
& \bestscore{14.9} & \bestscore{25.18}
& \bestscore{28.8} & \bestscore{24.43} \\
\bottomrule
\end{tabular}
\label{tab_real}
\vspace{-4mm}
\end{table}
\begin{figure}[t]
  \centering
  \includegraphics[width=\columnwidth]{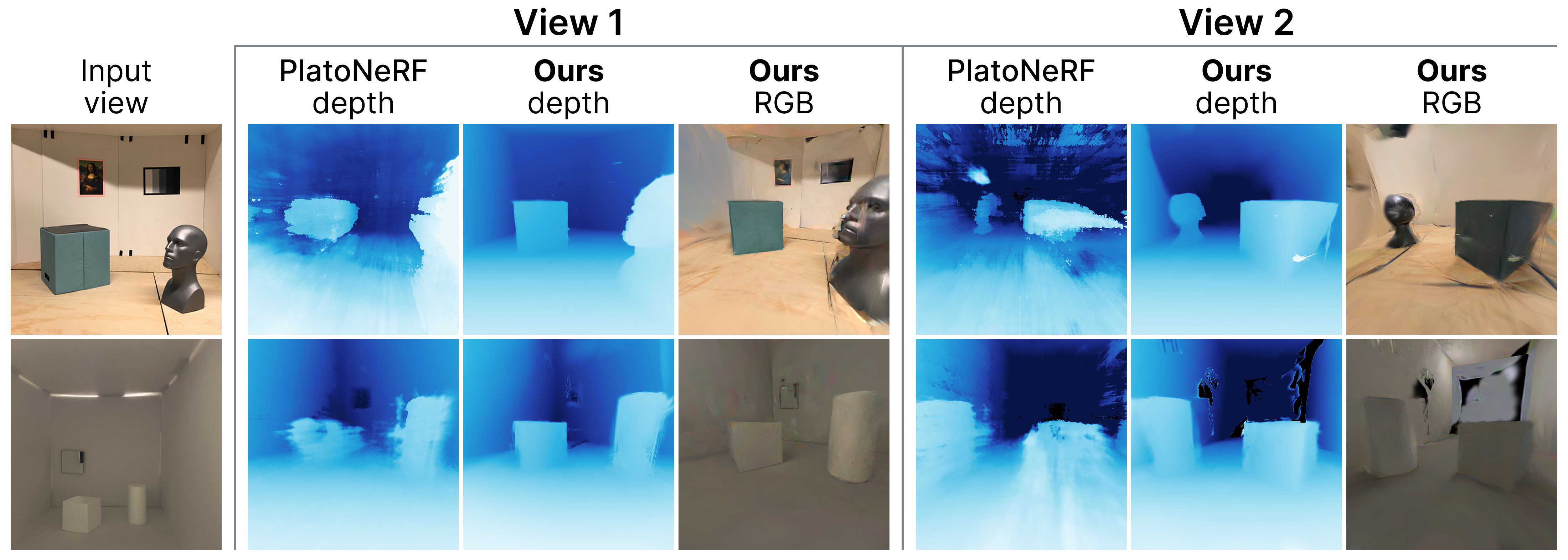}
\caption{
\textbf{Qualitative real-world reconstruction results.}
Novel-view depth and RGB renderings on Mannequin (row 1) and Geometric (row 2) scenes. Compared with PlatoNeRF, our method recovers cleaner depth and more coherent scene structure. Our reconstructed 3D scenes also support textured novel-view rendering.
}
 \label{fig:real_qual}
 \vspace{-6mm}
 \end{figure}

 \vspace{2mm}
\noindent\textbf{Real-World Performance.}
We further evaluate on real-world two-bounce LiDAR data, where noise and limited illumination make geometric reconstruction more challenging. On Geometric (Table~\ref{tab_real}), our RGB-refined reconstruction reduces mean depth error relative to PlatoNeRF by $24.1\%$ over the full orbit and $29.7\%$ over the occluded half with 16 illumination points. Even with only a single illumination point, we achieve reductions of $20.2\%$ and $22.0\%$, respectively, alongside depth PSNR improvements of $3.36$ and $3.76$\,dB. The larger gains on the occluded half are particularly significant, as these viewpoints reveal space hidden from the reference RGB image.

RGB refinement becomes increasingly important as LiDAR measurements become sparse. With 16 illumination points, refinement reduces mean depth error relative to our LiDAR-only reconstruction by $20.0\%$ over the full orbit and $31.0\%$ over the occluded half. Under single-point illumination, these reductions increase to $47.6\%$ and $54.1\%$, respectively. While the LiDAR-only reconstruction struggles under severely limited illumination, generative RGB refinement substantially improves geometric accuracy, compensating for weak indirect ToF constraints.

Qualitative results in Fig.~\ref{fig:real_qual} further demonstrate our ability to recover coherent scene geometry and textured novel views from real captures. On Mannequin, our reconstruction produces substantially cleaner depth and more clearly defined scene structure, including the mannequin head, whose intricate geometry falls outside our DiT's fine-tuning distribution. Similar improvements in geometric structure are observed on Geometric. However, the recovered RGB textures exhibit artifacts in both scenes, particularly on Geometric, where the predominantly beige surfaces and specular mirror are poorly represented in the DiT's training. 

\subsection{Ablations}
Below we ablate key components of our method. Additional ablations, including extensions to other sensing settings like \textit{three-bounce} LiDAR, are provided in supp. Sec. \ref{sec:three_bounce_lidar}.

\begin{figure}[t]
    \centering
    \includegraphics[width=1.0\columnwidth,keepaspectratio]{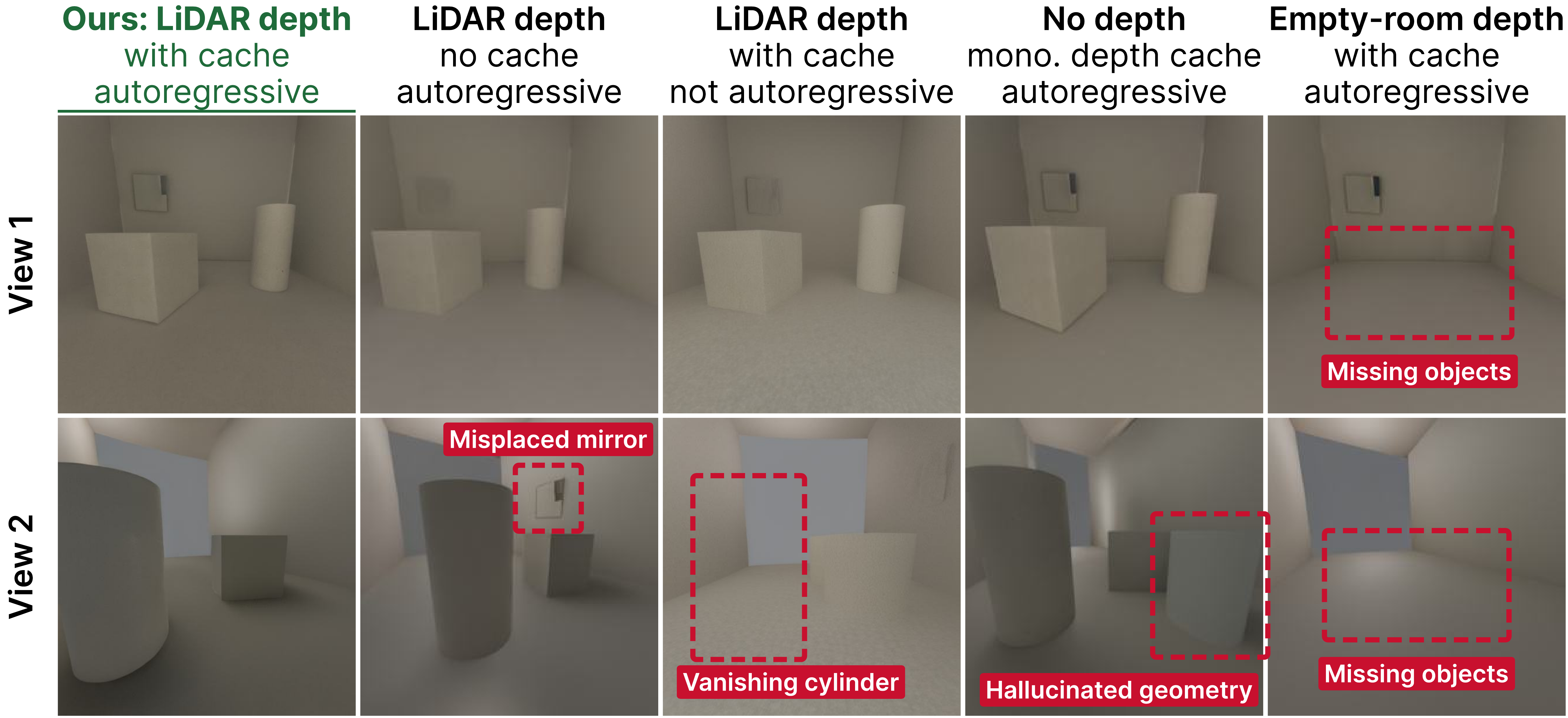}
    \caption{
    \textbf{Ablation of depth and 3D cache conditioning.} We compare our full method against variants without cache conditioning, without autoregressive generation (reference-image-only cache with a single rollout), without depth conditioning (using monocular estimates for cache construction), and with empty-room depth. These ablations result in misplaced, disappearing, hallucinated, or missing objects, highlighting the importance of each component for cross-view consistency.
    }
    \label{fig:depth_cache_abl}
    \vspace{-6mm}
\end{figure}

\vspace{2mm}
\noindent\textbf{Depth \& 3D Cache Conditioning.}
We ablate the effects of depth conditioning, 3D caching, and autoregressive generation in Fig.~\ref{fig:depth_cache_abl}. Removing the cache leads to inconsistent object placement across views (e.g., a misplaced mirror), while disabling autoregressive generation (i.e., caching only the input image and generating all remaining views in a single rollout) causes objects to vanish. Removing LiDAR depth conditioning while using monocular depth for caching introduces hallucinated geometry, whereas using empty-room depth removes the objects entirely. These results highlight the respective roles of physically-grounded depth, 3D cache conditioning, and autoregressive generation in maintaining geometric and multi-view consistency.

\begin{figure}[h]
    \centering
    \includegraphics[width=0.85\linewidth]{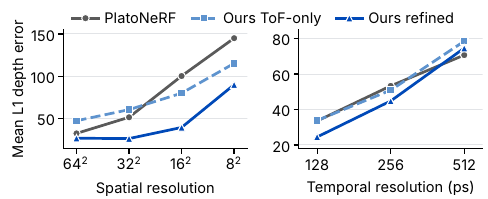}
    \caption{\textbf{Resolution ablation.} Mean depth L1 error under spatial subsampling (left) and coarser temporal bins (right). RGB refinement recovers geometry under sparse spatial measurements, while coarse temporal bins limit all methods.}
    
    \label{fig:spatial_temporal}
    \vspace{-4mm}
\end{figure}

\vspace{2mm}
\noindent\textbf{Spatial \& Temporal Resolution.}
We evaluate a simulated scene containing a chair with self-occlusions under varying levels of spatial subsampling (8--64$\times$) and temporal binning (128--512\,ps). As shown in Fig.~\ref{fig:spatial_temporal}, RGB refinement recovers missing geometry at low resolution, achieving the lowest depth error across all spatial resolutions. Under coarser temporal binning, both methods exhibit similar degradation, with our refined reconstruction outperforming PlatoNeRF at 128 and 256\,ps and achieving comparable performance at 512\,ps (likely due to NeRF's inherent smoothness prior).

\begin{figure}[t]
  \centering
  \includegraphics[width=0.95\linewidth]{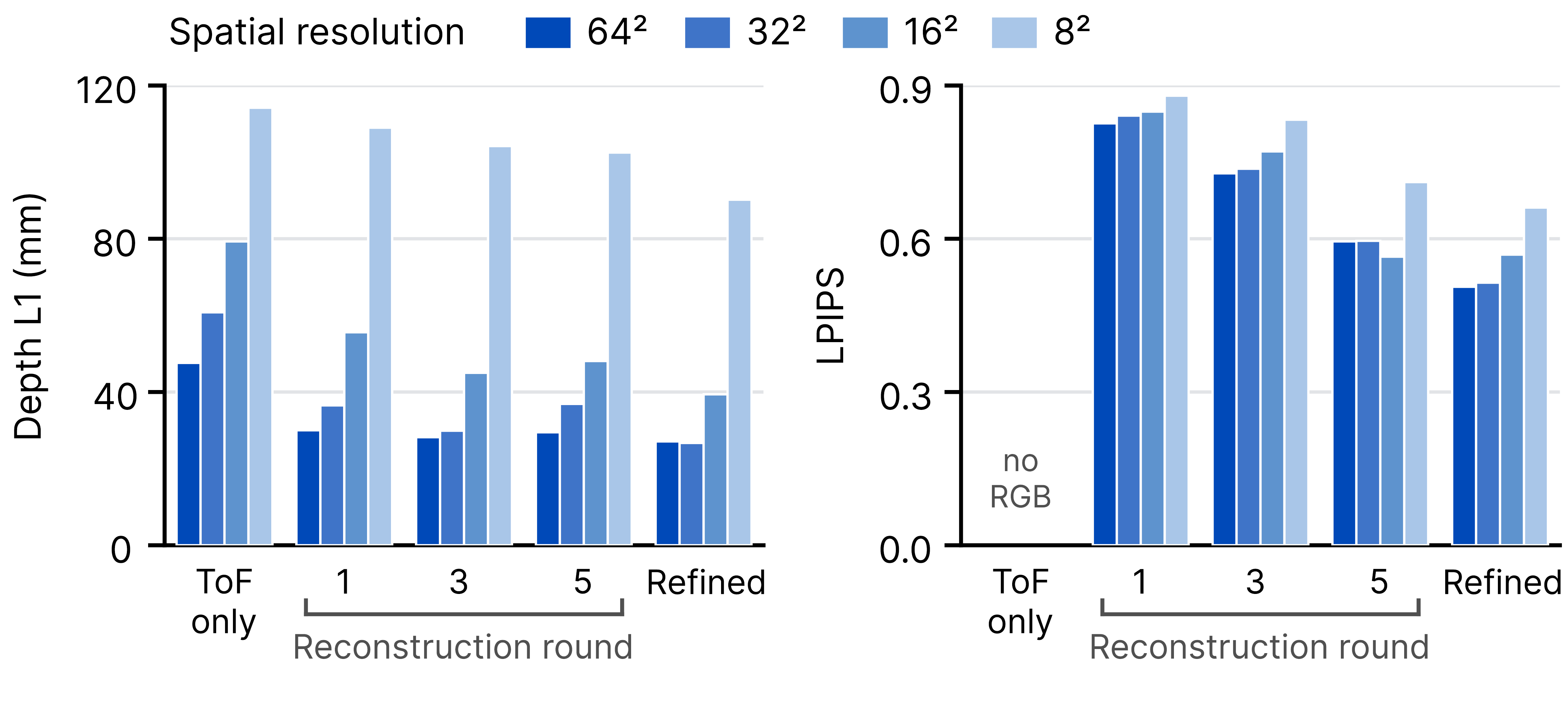}
  \caption{\textbf{Effect of progressive distillation.}
    Mean depth L1 error (left) and RGB LPIPS (right) on the spatial resolution ablation reconstructions after
    LiDAR-only supervision, rounds \{1, 3, 5\}, and the refinement
    module (Sec.~\ref{sec:refine}).
    RGB distillation reduces depth error relative to the LiDAR-only reconstruction and the refinement module gives the lowest depth error and the lowest LPIPS.}
  \label{fig:iterative_abl}
  \vspace{-6mm}
\end{figure}

\vspace{2mm}
\noindent\textbf{Reconstruction \& Refinement.} Fig.~\ref{fig:iterative_abl} tracks depth and appearance across all stages of our method. Distilling the first round of generated RGB views already reduces depth error relative to the LiDAR-only reconstruction across all spatial resolutions. Depth error converges after Round~3, while LPIPS continues to drop with each round. Final refinement gives the lowest depth error at every resolution.

To isolate the effect of the autoregressive schedule, we compare against a
variant that generates the full RGB orbit in one-shot
and distills it for the same number of iterations as our progressive schedule. The variant reaches a
depth error of 35.0, 35.9, 49.2 and 103.8 mm across the four
resolutions, compared with 27.1, 26.7, 39.4 and 90.2 mm for our pipeline.
Its LPIPS is also higher at every resolution: 0.603, 0.607, 0.637 and 0.708 versus
0.506, 0.514, 0.569 and 0.661 for ours.

\section{Conclusion}
\label{sec:conclusion}

We present PlatoGRT, a method
for textured 3D reconstruction from a single RGB
image and two-bounce LiDAR. PlatoGRT combines RGB
appearance priors with LiDAR constraints on visible
depth and occluded geometry through progressive
reconstruction: LiDAR-derived geometry guides video
diffusion to generate consistent novel views, which
in turn refine underconstrained geometry.
Across simulated scenes, PlatoGRT outperforms
RGB-only, depth-conditioned, and LiDAR-based baselines,
with substantial improvements on real-world scenes.
Ablations show that its advantage grows with fewer
illumination points and lower sensor resolution.

\vspace{2mm}
\noindent
\textbf{Limitations.}
Both the LiDAR and RGB portions of our 3D reconstruction assume diffuse reflectance, leaving specular modeling to future work. Our method also struggles on scenes significantly outside its training distribution, as we show in the suppl. materials.

\vspace{2mm}
\noindent
\textbf{Future Work.}
Our work opens new possibilities for combining indirect
LiDAR measurements with large-scale generative video models.
Promising directions include extending our approach to
consumer-grade SPAD sensors~\cite{appleLidar2025}, which have
low resolution, multiplexed illumination, and crosstalk. Generative priors provide a promising direction to
mitigating these measurement challenges and enabling more accessible
recovery of hidden geometry.

\section*{Acknowledgments}
This material is based upon work supported by the Air Force Office of Scientific Research under award number FA9550-23-F-0014 in the amount of \$129,600. TK is also supported by the Draper Scholars Program at The Charles Stark Draper Laboratory, Inc.\par
{
    \small
    \bibliographystyle{ieeenat_fullname}
    \bibliography{refs}
}

\clearpage
\setcounter{page}{1}
\maketitlesupplementary
\setcounter{section}{0}
\renewcommand{\thesection}{\Alph{section}}
\renewcommand{\theHsection}{supp.\Alph{section}}

\addtocontents{toc}{\protect\contentsline {section}{SUPPSTART}{}{}}
\newif\ifinsupp
\insuppfalse
\begingroup
\makeatletter
\let\clearpage\relax
\renewcommand{\contentsname}{}
\setcounter{tocdepth}{2}
\let\oldcontentsline\contentsline
\renewcommand{\contentsline}[4]{%
  \def\temp{#2}%
  \def\marker{SUPPSTART}%
  \ifx\temp\marker
    \insupptrue
  \else
    \ifinsupp
      \oldcontentsline{#1}{#2}{#3}{#4}%
    \fi
  \fi
}%
\vspace{0.5em}
\noindent{\large\bfseries Contents}
\vspace{-2.5em}
\renewcommand*\l@section[2]{%
  \ifnum \c@tocdepth >\z@
    \addpenalty\@secpenalty
    \addvspace{-0.35em \@plus\p@}%
    \setlength\@tempdima{1.5em}%
    \begingroup
      \parindent \z@
      \rightskip \@pnumwidth
      \parfillskip -\@pnumwidth
      \leavevmode \bfseries
      \advance\leftskip\@tempdima
      \hskip -\leftskip
      #1\nobreak\hfil
      \nobreak\hb@xt@\@pnumwidth{\hss #2}\par
    \endgroup
  \fi
}
\tableofcontents
\makeatother
\endgroup

\section{Discussion of Baselines and Results}
PlatoGRT combines 3D caching, alternating generation and reconstruction, and diffusion-based refinement in a framework that uses measured two-bounce LiDAR geometry to guide generation and constrain reconstruction throughout the process. Unlike prior approaches, this includes geometry entirely hidden from the camera's view.

Since no prior method uses RGB and two-bounce LiDAR together for scene-level reconstruction, we compare geometry against PlatoNeRF using the same LiDAR measurements, and appearance against single-image novel-view synthesis methods. The latter provide a comparison for what generative priors can achieve from the same RGB image without LiDAR.

To distinguish the benefits of the LiDAR measurements from those of our approach, we also evaluate a depth-conditioned Wan2.1 baseline using our LiDAR-derived depth at every target view. We additionally replace the monocular depth in GEN3C's cache with our depth estimates, but find that this produces only limited improvements.

For the RGB comparisons, baseline metrics are computed directly on generated frames, while ours are computed on views rendered from a single 3D reconstruction. Inconsistencies between generated views can introduce oversmoothing or artifacts during 3D reconstruction, whereas the baselines can maintain high per-frame fidelity despite inconsistencies across views.

LiDAR provides geometric constraints for surfaces that are hidden from the RGB camera, but it does not tell us what those surfaces look like. Their appearance must therefore be generated by the diffusion prior. This is reflected in the variation across three sampler seeds (Tab.~\ref{tab:supp_seed_variance}): the standard deviation of RGB PSNR is 1–2 dB, while that of depth L1 is about 1 mm or less.

In addition to the six-scene simulated benchmark, five of which contain fully hidden objects and three of which include objects outside the DiT's fine-tuning distribution, we evaluate on:

\begin{itemize}

\item four successful out-of-distribution simulated scenes: Elephant, Dragon, Triceratops, and Desk with curved walls and new textures;

\item two failure cases of simulated scenes with fully occluded out-of-distribution objects: hidden elephant and hidden teapot;

\item three simulated chair scenes with three-bounce LiDAR;

\item two real captures from SB3D and PlatoNeRF.

\end{itemize}

We also test sensitivity to SPAD resolution, temporal resolution, and the number of illumination points, including a setting with just one illumination point on the real capture from SB3D in the main paper. For context, PlatoNeRF only evaluates on four simulated scenes and one real capture.

The 47\% depth L1 reduction stated in the abstract compares our final textured reconstruction against PlatoNeRF on the simulated Bunny scene over the full orbit (main paper, Tab. 2), computed from unrounded errors (at the two-decimal precision reported in Tab. 2, the same values (0.06 m → 0.03 m) would round to 50\%).

\section{Gaussian Reconstruction with LiDAR \& RGB: Implementation Details}
\label{sec:supp-reconstruction}

\noindent\textbf{Initialization and Optimization.}
Shadow labels are extracted with PlatoNeRF's matched filter in simulation and taken from each capture's release for real data, and, as in PlatoNeRF, rays within 0.05\,rad of the laser beam are excluded from the ToF terms.
Gaussians are initialized uniformly inside a slightly widened SPAD frustum without using scene geometry, and the LiDAR-only reconstruction runs for 35,000 iterations.
Remaining hyperparameters will be included in our code, which will be made public upon publication.

\vspace{2mm}
\noindent\textbf{Photometric Supervision and Distillation.}
We sample $64 \times 64$ patches and use VGG-based LPIPS.
Each distillation iteration takes one patch from the reference image and one from a randomly chosen generated view, so the two sources contribute separate terms regardless of how many views have been generated.

\vspace{2mm}
\noindent\textbf{Geometric Regularization.}
$\mathcal{L}_{\text{reg}}$ bounds each Gaussian's per-axis scale and its extent along the thinnest axis, keeping Gaussians close to the surfaces they represent during RGB distillation. For real captures, whose LiDAR labels are noisier, it additionally penalizes in-plane anisotropy and misalignment between each Gaussian's normal and the surface normal estimated from the rendered SPAD depth. Room surfaces never observed by the sensor are completed by locally extending smooth regions of the measured surface, a lightweight interpolation prior comparable to the smoothness bias of NeRF-based reconstruction.

\section{LiDAR-Guided Novel-View Diffusion: Implementation Details}
\label{sec:supp-controlnet}

\noindent\textbf{Backbone and Conditioning.}
We build on Wan2.1-Fun-1.3B-Control, a depth-conditioned latent video DiT trained with flow matching.
The transformer receives the noisy video latents concatenated along the channel dimension with the encoded depth-control video and the encoded reference image, which occupies the first position of its sequence with zeros elsewhere, and a CLIP encoding of the reference image enters through cross-attention.
We add one input to this stack: the VAE-encoded 3D cache video, which enters through 16 additional input channels whose weights are zero-initialized, so that the fine-tuned model starts out identical to the backbone and learns to use the cache during training.
Rendered depth is converted to disparity and normalized with one set of constants for the whole orbit, and the text pathway receives the embedding of an empty string.

\vspace{2mm}
\noindent\textbf{Arms, Chains, and Cache.}
Each arm contains 13 frames spanning $43.2^\circ$ at $3.6^\circ$ spacing, and the DiT generates one arm at a time, anchored on its first frame.
In simulation, where the SPAD view coincides with the first orbit camera, arms are generated in both directions from the reference and meet on the far side of the orbit after five rounds.
In the real captures, the co-located reference camera lies off the evaluation orbit; we therefore further fine-tune the DiT on synthetic scenes rendered with an off-orbit reference, pin the reference image in every arm alongside the preceding arm's final frame, and generate a single chain of nine arms around the orbit.
The anchor of each new arm is the last frame of the previous one, so the 3D cache is carried autoregressively around the orbit.
The cache back-projects each target view through its rendered depth, projects the points into the anchor view, and transfers the anchor's color where the anchor's depth agrees within $\epsilon = 10$\,cm; pixels the anchor does not see are set to zero.
At every denoising step, the first-frame latent is replaced by the clean anchor latent.

\vspace{2mm}
\noindent\textbf{Training and Inference.}
We fine-tune on the 5,400-scene synthetic corpus described in Sec.~5.1 of the main paper, each scene rendered from 100 viewpoints on a $360^\circ$ orbit of random radius and camera height with a random room size, with conditioning depth taken from deliberately underfitted 3DGS reconstructions.
After an initial fine-tuning stage on noisy depth without the cache, we train with the cache for 40,000 steps at an effective batch size of 4, with learning rates of $10^{-5}$ for existing parameters and $10^{-4}$ for the cache channels.
Arms are generated with 50 sampling steps.

\vspace{2mm}
\noindent\textbf{Final Appearance Refinement.}
After the last reconstruction round, we render RGB and depth from PlatoGRT across the full orbit.
A second model with the same architecture and conditioning channels as the arm generator jointly refines all 100 frames with only the reference view fixed. Unlike the arm generator, whose cache is the anchor image warped into each target view, its cache is the dense RGB render of the distilled reconstruction at every frame, paired with the corresponding rendered depth.
We fine-tune this model for 8,000 steps on the same synthetic scene corpus, using training caches constructed from first-stage generation rollouts.
Finally, we distill the refined views into PlatoGRT, jointly optimizing geometry and appearance.
We apply this refinement on the simulated benchmark. Real captures have no ground-truth novel-view RGB, so we report them after the last reconstruction round without this refinement; their depth gains (main paper, Tab.~3) therefore come from distilling the round-wise generated views alone.

\section{Additional Metrics on Main Paper Scenes}

\begin{table*}[t]
\centering
\footnotesize
\setlength{\tabcolsep}{3pt}
\resizebox{\textwidth}{!}{%
\begin{tabular}{lcccccccccccccccccc}
\toprule
& \multicolumn{6}{c}{\textbf{PSNR} $\uparrow$}
& \multicolumn{6}{c}{\textbf{MS-SSIM} $\uparrow$}
& \multicolumn{6}{c}{\textbf{LPIPS} $\downarrow$} \\
\cmidrule(lr){2-7}
\cmidrule(lr){8-13}
\cmidrule(lr){14-19}
Method
& Desk & Comp. & Cab. & Snail & Bunny & Cow
& Desk & Comp. & Cab. & Snail & Bunny & Cow
& Desk & Comp. & Cab. & Snail & Bunny & Cow \\
\midrule
CameraCtrl & 13.37 & 15.23 & 9.77 & 11.85 & 11.11 & 10.70 & \secondscore{0.465} & 0.546 & 0.285 & 0.416 & 0.430 & 0.360 & 0.627 & 0.520 & 0.711 & 0.630 & 0.641 & 0.669 \\

CamI2V
& 12.99 & 11.89 & 11.13 & 8.69 & 8.82 & 11.42
& 0.338 & 0.313 & 0.360 & 0.260 & 0.275 & 0.368
& 0.572 & 0.643 & 0.672 & 0.727 & 0.659 & 0.707 \\

ViewCrafter
& 12.50 & 11.92 & 9.84 & 10.34 & 8.77 & 10.35
& 0.402 & 0.302 & 0.324 & 0.205 & 0.230 & 0.227
& 0.523 & 0.576 & 0.632 & 0.678 & 0.651 & 0.667 \\

SEVA
& 9.23 & 8.64 & 12.96 & 10.36 & 8.32 & 8.66
& 0.133 & 0.227 & 0.389 & 0.127 & 0.136 & 0.202
& 0.623 & 0.679 & \secondscore{0.500} & 0.592 & 0.637 & 0.647 \\

Scene Splatter
& 10.73 & 11.72 & 7.86 & 9.62 & 9.42 & 10.58
& 0.161 & 0.223 & 0.122 & 0.256 & 0.234 & 0.235
& 0.674 & 0.601 & 0.782 & 0.716 & 0.658 & 0.698 \\

GEN3C
& \secondscore{14.44} & \secondscore{16.00} & 12.11 & 13.16 & \secondscore{12.63} & \secondscore{14.59}
& 0.344 & \secondscore{0.548} & 0.359 & 0.394 & 0.371 & \secondscore{0.466}
& 0.535 & 0.463 & 0.549 & 0.496 & 0.508 & 0.513 \\

WorldStereo
& 13.95 & 13.61 & 11.60 & 10.21 & 10.77 & 9.07
& 0.382 & 0.428 & 0.285 & 0.150 & 0.204 & 0.164
& \secondscore{0.481} & 0.456 & 0.590 & 0.585 & 0.526 & 0.667 \\

Wan2.1 Video
& 12.57 & 14.24 & \secondscore{13.47} & \secondscore{14.37} & 10.83 & 14.26
& 0.343 & 0.480 & \secondscore{0.399} & \secondscore{0.489} & \secondscore{0.514} & 0.456
& 0.537 & \secondscore{0.451} & 0.547 & \secondscore{0.433} & \secondscore{0.463} & \secondscore{0.459} \\

\midrule
\textbf{Ours}
& \bestscore{19.21} & \bestscore{16.10} & \bestscore{17.14} & \bestscore{18.12} & \bestscore{20.08} & \bestscore{20.03}
& \bestscore{0.609} & \bestscore{0.721} & \bestscore{0.582} & \bestscore{0.656} & \bestscore{0.696} & \bestscore{0.599}
& \bestscore{0.385} & \bestscore{0.320} & \bestscore{0.420} & \bestscore{0.363} & \bestscore{0.350} & \bestscore{0.404} \\
\bottomrule
\end{tabular}}

\caption{
\textbf{NVS comparison on occluded views.}
The evaluation setup is identical to Tab. 1 of the main paper,
but restricted to the occluded half of the orbit (frames 25--75)
to isolate performance on the hidden side of each scene.
We compare against RGB-only baselines and depth-conditioned
Wan2.1 Video, which receives depth from our LiDAR-only reconstruction.
Our method reconstructs a complete, textured 3D scene.
\textbf{Green}: best; \textbf{yellow}: second-best.
}
\label{tab:supp_nvs_hidden}
\end{table*}

\begin{table}[t]
\centering
\footnotesize
\setlength{\tabcolsep}{3pt}
\resizebox{\columnwidth}{!}{%
\begin{tabular}{llcccc}
\toprule
& & & & \multicolumn{2}{c}{\textbf{Ours}} \\
\cmidrule(lr){5-6}
Scene & Metric & WorldStereo & PlatoNeRF & LiDAR-only & RGB-refined \\
\midrule

\multirow{2}{*}{Desk}
& L1 (m) $\downarrow$
& 0.36 & 0.13 & \bestscore{0.08} & \bestscore{0.08} \\
& PSNR (dB) $\uparrow$
& 18.19 & 23.98 & \bestscore{26.95} & \secondscore{26.53} \\
\midrule

\multirow{2}{*}{Computer}
& L1 (m) $\downarrow$
& 0.81 & 0.09 & \bestscore{0.06} & \bestscore{0.06} \\
& PSNR (dB) $\uparrow$
& 14.54 & 24.96 & \bestscore{28.69} & \secondscore{26.84} \\
\midrule

\multirow{2}{*}{Cabinet}
& L1 (m) $\downarrow$
& 0.51 & \secondscore{0.09} & \secondscore{0.09} & \bestscore{0.04} \\
& PSNR (dB) $\uparrow$
& 14.82 & 26.14 & \secondscore{27.61} & \bestscore{29.54} \\
\midrule

\multirow{2}{*}{Snail}
& L1 (m) $\downarrow$
& 0.38 & 0.07 & \bestscore{0.04} & \bestscore{0.04} \\
& PSNR (dB) $\uparrow$
& 17.76 & 27.41 & \bestscore{33.59} & \secondscore{29.30} \\
\midrule

\multirow{2}{*}{Bunny}
& L1 (m) $\downarrow$
& 0.63 & 0.07 & \bestscore{0.03} & \secondscore{0.04} \\
& PSNR (dB) $\uparrow$
& 15.76 & 26.83 & \bestscore{32.55} & \secondscore{29.67} \\
\midrule

\multirow{2}{*}{Cow}
& L1 (m) $\downarrow$
& 0.55 & 0.09 & \bestscore{0.05} & \bestscore{0.05} \\
& PSNR (dB) $\uparrow$
& 16.28 & 27.52 & \bestscore{30.70} & \secondscore{29.37} \\
\bottomrule
\end{tabular}}

\caption{
\textbf{Occluded depth metrics on simulated benchmark.}
Same setup as Tab. 2 of the main paper but over the occluded half of evaluation orbit to isolate results on the hidden side of the scene. Comparison with WorldStereo and PlatoNeRF~\cite{platonerf}
on six scenes. Mean L1 depth error (m) and mean per-frame depth PSNR (dB)
are reported over ground-truth surface pixels within
the SPAD frustum.
\textbf{Green}: best; \textbf{yellow}: second-best,
with ties highlighted equally.
}
\label{tab:supp_sim_hidden}
\end{table}

\vspace{2mm}
\noindent\textbf{Performance on Occluded Views.}
In addition to the full-orbit evaluations in the main paper, we report RGB and depth metrics restricted to the occluded half of the evaluation orbit (frames 25--75). These viewpoints expose regions hidden from the reference camera, allowing us to evaluate the reconstruction of unobserved geometry and appearance more directly.

As shown in Tab.~\ref{tab:supp_nvs_hidden}, PlatoGRT achieves the best PSNR, MS-SSIM, and LPIPS across all six scenes, consistent with the full-orbit results. The advantage is particularly evident on scenes containing fully occluded objects, where RGB-only baselines must infer their appearance without access to the indirect geometric information provided by LiDAR. Similarly, Tab.~\ref{tab:supp_sim_hidden} shows that our reconstructions achieve lower depth error than PlatoNeRF and WorldStereo on the hidden side of every scene. These results indicate that our improvements extend beyond the visible surfaces and persist in regions where reconstruction relies heavily on indirect measurements and generative priors. Relative to our LiDAR-only reconstruction, refinement leaves hidden-side L1 error unchanged in most scenes, substantially reduces it on Cabinet, and slightly increases it on Bunny, while depth PSNR decreases in most scenes, reflecting the small geometric deviations that generated content can introduce (main paper, Sec.~5.2).

\begin{figure*}[t]
  \centering
  \includegraphics[width=\textwidth]{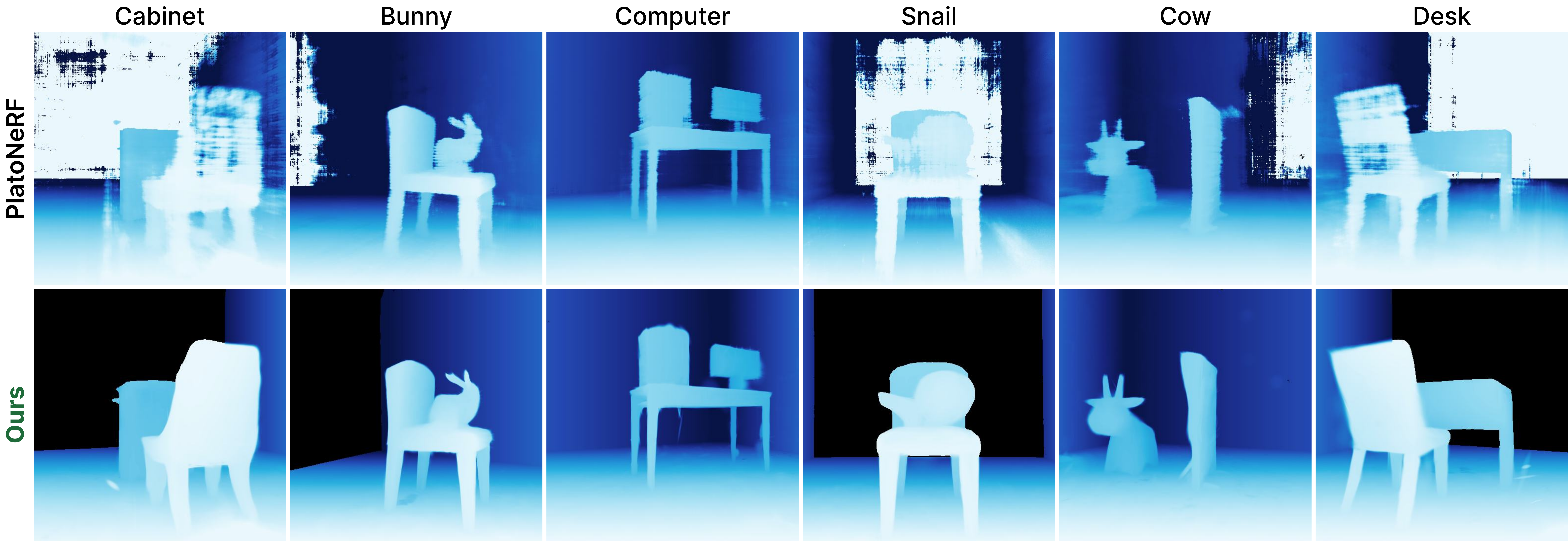}
  \caption{\textbf{Qualitative depth comparison with PlatoNeRF.}
  Rendered depth maps for the six simulated scenes evaluated quantitatively in Tab.~2 of the main paper, from PlatoNeRF (top) and our final reconstruction (bottom), shown from the same viewpoints (lighter is closer).
  PlatoNeRF blurs thin structures such as chair legs and backrests, while our method recovers sharper object boundaries.}
  \label{fig:qualitative_depth_comp}
\end{figure*}

\vspace{2mm}
\noindent\textbf{Qualitative Geometry Comparison.}
Fig.~\ref{fig:qualitative_depth_comp} compares depth renderings from PlatoNeRF and our final reconstruction on the six simulated benchmark scenes. PlatoNeRF blurs or leaves incomplete thin structures such as chair legs and backrests, whereas PlatoGRT reconstructs more sharply defined objects, including those occluded from the reference view.

\begin{figure}[h]
    \centering
    \includegraphics[width=0.85\linewidth]{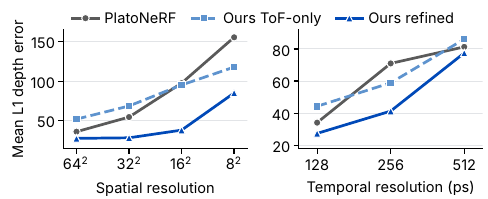}
    \caption{\textbf{Occluded resolution ablation.} Same setup as Fig. 7 of the main paper, but over exclusively the occluded half of the evaluation orbit. Mean depth L1 error under spatial subsampling (left) and coarser temporal bins (right). RGB refinement recovers geometry under sparse spatial measurements, while coarse temporal bins limit all methods.}
    \label{fig:spatial_temporal_occluded}
    \vspace{-4mm}
\end{figure}

\vspace{2mm}
\noindent\textbf{Resolution Ablation on Occluded Views.}
Fig.~\ref{fig:spatial_temporal_occluded} extends the spatial and temporal resolution ablations from the main paper to the occluded half of the evaluation orbit. Under spatial subsampling, RGB refinement substantially reduces depth error relative to our LiDAR-only reconstruction and PlatoNeRF, with the largest advantage over PlatoNeRF at the lowest spatial resolution. Under coarser temporal binning, all methods degrade as the measurements provide less precise path-length constraints, although RGB refinement maintains lower error at 128 and 256\,ps.

\section{Additional OOD Scenes}
We further evaluate PlatoGRT on four simulated scenes outside the diffusion model's training distribution. Three contain single self-occluding objects (Elephant, Dragon, and Triceratops), while the fourth modifies the Desk scene from our main benchmark with curved room walls and different floor and wall textures. These experiments test whether RGB refinement can improve geometry when the scene contains unfamiliar objects or departs from the planar room layouts used during training.

\begin{figure}[t]
  \centering
  \includegraphics[width=\linewidth]{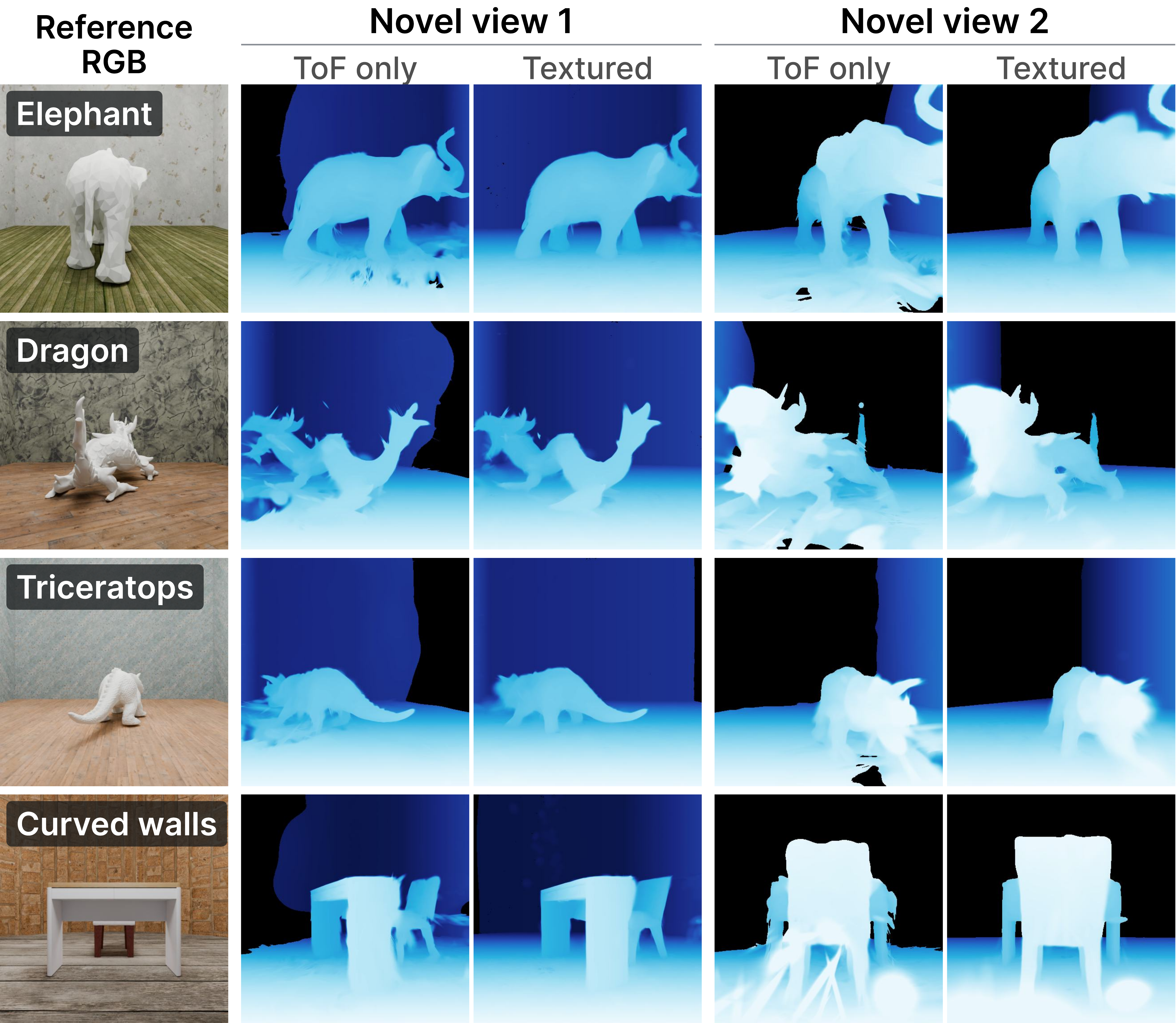}
  \caption{\textbf{Out-of-distribution simulated scenes.}
  We evaluate on three self-occluding objects (Elephant, Dragon, Triceratops) and on a room with curved walls, showing the reference RGB view and depth from two novel views before (ToF only) and after texture distillation (Textured).
  LiDAR-only reconstructions contain streaks and floaters around thin and self-occluded parts, such as the dragon's spines and the area under the desk, while texture distillation removes these artifacts and recovers cleaner object silhouettes.}
  \label{fig:ood_sim_scenes}
\end{figure}

Tab.~\ref{tab:supp_ood_geometry} shows that RGB refinement reduces mean depth L1 error across all four scenes, both over the full orbit and the occluded half. The improvements are consistent despite the unfamiliar object geometries, including thin and intricate structures that are difficult to reconstruct from indirect LiDAR measurements alone. Fig.~\ref{fig:ood_sim_scenes} illustrates these differences qualitatively. The initial LiDAR-only reconstructions contain floaters, streaks, and incomplete surfaces, particularly around the dragon's spines and beneath the desk. After RGB distillation, these artifacts are reduced and the reconstructed objects have cleaner silhouettes. These results demonstrate that generative RGB supervision can improve geometric reconstruction even on scenes outside the diffusion model's training distribution.

\begin{figure}[t]
  \centering
  \includegraphics[width=\linewidth]{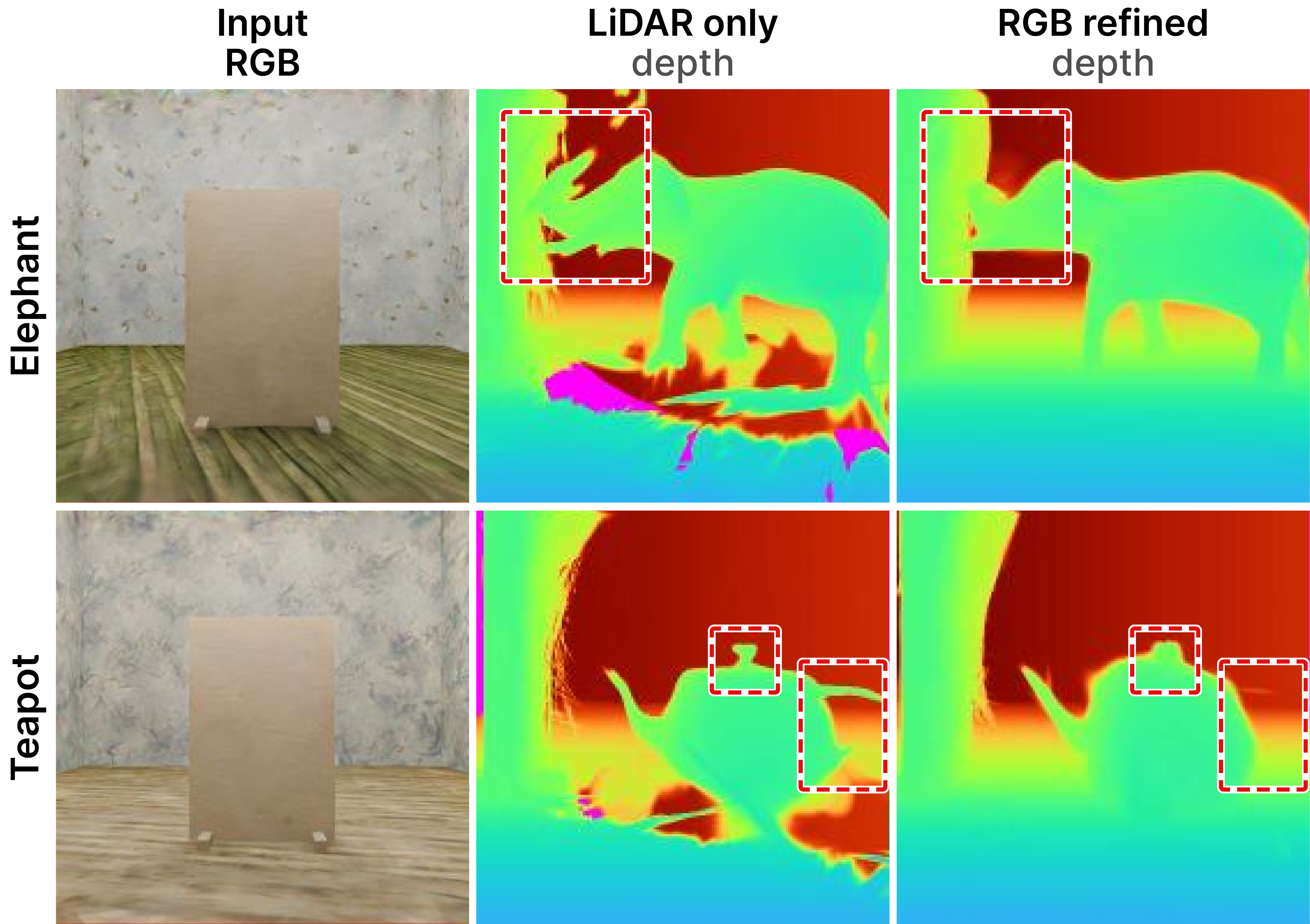}
  \caption{\textbf{Failure cases under full occlusion of out-of-distribution objects.}
  The object is fully hidden in the input RGB view (left). We show side-profile depth from LiDAR alone and after RGB refinement.
  Without any visible appearance, the video prior hallucinates a plausible but geometrically inaccurate object, and refinement follows it: thin structures that the LiDAR reconstruction correctly recovers (red boxes) are removed, such as the elephant's trunk and tusks and the teapot's handle, while the teapot's lid knob is largely flattened.}
  \label{fig:ood_failure_cases}
\end{figure}

Fig.~\ref{fig:ood_failure_cases} illustrates the primary failure mode of our approach when reconstructing fully occluded, out-of-distribution objects. In these cases, the generative RGB prior can override geometric details correctly recovered by the LiDAR reconstruction, removing the elephant's trunk and tusks, as well as the teapot's partially reconstructed handle, and flattening its lid knob.

\begin{table}[t]
\centering
\footnotesize
\setlength{\tabcolsep}{3pt}
\begin{tabular}{llcc}
\toprule
& & \textbf{LiDAR-only} & \textbf{RGB-refined} \\
Scene & Evaluation
& L1 (mm) $\downarrow$ & L1 (mm) $\downarrow$ \\
\midrule

\multirow{2}{*}{Elephant}
& Full orbit
& 46.9 & \bestscore{41.3} \\
& Occluded half
& 56.4 & \bestscore{46.5} \\
\midrule

\multirow{2}{*}{Dragon}
& Full orbit
& 49.5 & \bestscore{42.0} \\
& Occluded half
& 70.4 & \bestscore{59.1} \\
\midrule

\multirow{2}{*}{Triceratops}
& Full orbit
& 27.7 & \bestscore{23.7} \\
& Occluded half
& 43.2 & \bestscore{36.8} \\
\midrule

\multirow{2}{*}{Curved Walls}
& Full orbit
& 77.6 & \bestscore{64.3} \\
& Occluded half
& 97.3 & \bestscore{77.8} \\
\bottomrule
\end{tabular}

\caption{
\textbf{Generalization to out-of-distribution geometry.}
We evaluate PlatoGRT on three single-object scenes with
self-occluded objects (Elephant, Dragon, and Triceratops)
outside the diffusion model's training distribution,
as well as Desk from the simulated benchmark modified with curved walls
and different wall and floor textures.
We report mean depth L1 error (mm)
over the full evaluation orbit and the occluded half
(frames 25--75).
RGB refinement reduces depth L1 error across all scenes,
including on occluded views, demonstrating its ability
to improve geometry beyond the training distribution.
\textbf{Green}: best within each scene and evaluation setting.
}
\label{tab:supp_ood_geometry}
\end{table}

\section{Additional Ablations}
\label{sec:additional_ablations}

\begin{figure}[t]
  \centering
  \includegraphics[width=\linewidth]{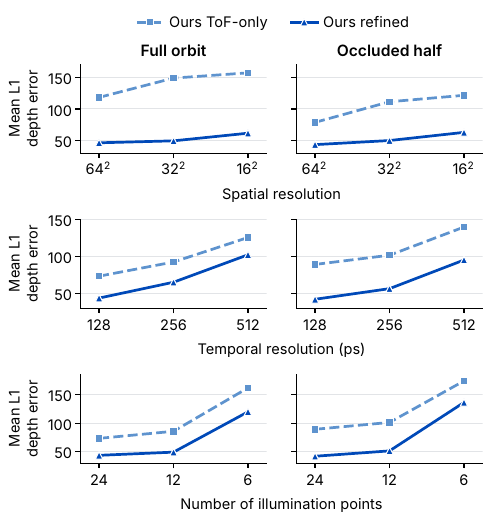}
  \caption{\textbf{Sensitivity to LiDAR spatial resolution, temporal resolution, and number of illumination points.}
  We evaluate on Cabinet from the simulated benchmark to show the impact of texture distillation on geometry refinement under full occlusion.
  We vary one factor at a time and report mean L1 depth error (mm) over the full evaluation orbit (left) and its occluded half (right).
  Refinement lowers error over the LiDAR-only reconstruction in every setting and stays below the LiDAR-only error at every spatial and temporal resolution; with only 6 illumination points both degrade, but refinement still reduces error by about 40\,mm.}
  \label{fig:resolution_lights_abl}
\end{figure}

\vspace{2mm}
\noindent\textbf{Sensitivity to LiDAR Measurements.}
We further examine the effects of spatial resolution, temporal resolution, and illumination sparsity on the Cabinet scene. Fig.~\ref{fig:resolution_lights_abl} reports mean depth L1 error over both the full orbit and its occluded half.

Reducing the SPAD spatial resolution from $64^2$ to $16^2$ increases depth error in the LiDAR-only reconstruction, while RGB refinement maintains substantially lower error across all resolutions. Similarly, increasing the temporal bin width from 128 to 512\,ps degrades both reconstructions, but the RGB-refined geometry remains consistently more accurate. These results demonstrate that generative RGB supervision can compensate for incomplete or inaccurate LiDAR geometry, particularly when the initial reconstruction is limited by sensor resolution.

\vspace{2mm}
\noindent\textbf{Illumination Sparsity.}
We also evaluate the effect of reducing the number of illumination points from 24 to 6. While both reconstructions degrade as illumination becomes sparser, RGB refinement consistently reduces depth error across both evaluation regions. With 6 illumination points, refinement lowers mean depth error by approximately 40\,mm compared to the LiDAR-only reconstruction, demonstrating its ability to recover more accurate geometry even under sparse illumination.

\vspace{2mm}
\noindent\textbf{Run-to-Run Variance.}
We evaluate the sensitivity of our reconstruction to diffusion sampling randomness by repeating the generative refinement stage with three different sampler seeds on Cabinet, Snail, and Bunny. As shown in Tab.~\ref{tab:supp_seed_variance}, depth reconstruction is stable across runs, with standard deviations of approximately 1\,mm or less in mean L1 error. RGB PSNR varies more substantially, with standard deviations of 1--2\,dB, while MS-SSIM and LPIPS remain comparatively stable. This difference reflects variation in the fine textures synthesized for unobserved surfaces, which can affect pixelwise appearance metrics without substantially changing the underlying geometry.
\begin{table}[t]
\centering
\setlength{\tabcolsep}{3pt}
\resizebox{\columnwidth}{!}{%
\begin{tabular}{lccccc}
\toprule
 & \multicolumn{2}{c}{Depth} & \multicolumn{3}{c}{RGB} \\
\cmidrule(lr){2-3} \cmidrule(lr){4-6}
Scene & L1 (mm) $\downarrow$ & PSNR (dB) $\uparrow$ & PSNR (dB) $\uparrow$ & MS-SSIM $\uparrow$ & LPIPS $\downarrow$ \\
\midrule
Cabinet & 44.4 $\pm$ 1.0 & 29.12 $\pm$ 0.38 & 17.66 $\pm$ 1.20 & 0.636 $\pm$ 0.011 & 0.369 $\pm$ 0.004 \\
Snail   & 32.3 $\pm$ 1.0 & 30.19 $\pm$ 0.18 & 19.88 $\pm$ 1.49 & 0.685 $\pm$ 0.015 & 0.356 $\pm$ 0.005 \\
Bunny   & 29.7 $\pm$ 0.2 & 29.58 $\pm$ 0.12 & 20.97 $\pm$ 2.09 & 0.716 $\pm$ 0.026 & 0.348 $\pm$ 0.004 \\
\bottomrule
\end{tabular}}
\caption{\textbf{Run-to-run variance of RGB distillation.} We evaluate three scenes from the simulated benchmark across three diffusion sampler seeds, keeping all other settings fixed. The LiDAR-only reconstruction is deterministic, so only the generative refinement stages are rerun. We report mean $\pm$ sample standard deviation across seeds for full-orbit depth L1 and PSNR, and RGB PSNR, MS-SSIM, and LPIPS over 99 novel views. Depth accuracy remains stable across runs, with a standard deviation of approximately 1\,mm, while RGB PSNR has a larger standard deviation (1--2\,dB) due to differences in generated textures. MS-SSIM and LPIPS remain comparatively stable.}
\label{tab:supp_seed_variance}
\end{table}

\vspace{2mm}
\noindent\textbf{3D Cache and Depth Conditioning.}
Tab.~\ref{tab:supp_cache_ablation} provides quantitative results for cache ablations on various simulated scenes. Removing the 3D cache increases LPIPS and reduces MS-SSIM across all three scenes. Replacing LiDAR depth with monocular depth for cache construction leads to substantially larger degradations in both metrics. Our full model achieves the best LPIPS and MS-SSIM on every scene, demonstrating the complementary benefits of physically grounded depth guidance and appearance propagation through the 3D cache.

We additionally investigate whether LiDAR-derived depth can improve existing RGB-only novel-view synthesis methods without retraining them to directly condition on depth. Specifically, we replace the monocular depth estimates used to construct GEN3C's 3D cache with our LiDAR-reconstructed metric depth. Tab.~\ref{tab:supp_lidar_cache_gen3c} shows improvements in MS-SSIM and LPIPS on several scenes, although PSNR changes are mixed. These results suggest that more accurate geometric correspondences can improve appearance consistency, but their benefit is limited when the generative model does not directly use the LiDAR geometry to constrain its predictions.

\begin{table}[t]
\centering
\footnotesize
\setlength{\tabcolsep}{3pt}
\begin{tabular}{lccc}
\toprule
Method & Snail & Bunny & Computer \\
\midrule

\multicolumn{4}{l}{\textbf{LPIPS} $\downarrow$} \\
Our 3D Cache
& \bestscore{0.362}
& \bestscore{0.327}
& \bestscore{0.291} \\
No 3D Cache
& \secondscore{0.391}
& \secondscore{0.355}
& \secondscore{0.315} \\
Mono. 3D Cache
& 0.438
& 0.448
& 0.390 \\
\midrule

\multicolumn{4}{l}{\textbf{MS-SSIM} $\uparrow$} \\
Our 3D Cache
& \bestscore{0.735}
& \bestscore{0.800}
& \bestscore{0.689} \\
No 3D Cache
& \secondscore{0.722}
& \secondscore{0.790}
& \secondscore{0.686} \\
Mono. 3D Cache
& 0.585
& 0.562
& 0.615 \\
\midrule

\multicolumn{4}{l}{\textbf{PSNR} $\uparrow$} \\
Our 3D Cache
& \bestscore{18.15}
& \bestscore{20.72}
& \secondscore{17.08} \\
No 3D Cache
& \secondscore{17.80}
& \secondscore{20.44}
& 16.85 \\
Mono. 3D Cache
& 17.08
& 15.61
& \bestscore{17.80} \\
\bottomrule
\end{tabular}

\caption{
\textbf{Ablation 3D cache conditioning.}
We evaluate the impact of our geometry-aware 3D cache
on novel-view synthesis (generated frames before distillation) using LPIPS, MS-SSIM, and PSNR
over 99 target views per scene.
Removing the cache reduces the quality of the generated content,
while replacing metric depth with monocular
depth for cache construction leads to further degradation.
Our full model achieves the best performance on LPIPS
and MS-SSIM across all three scenes.
\textbf{Green}: best; \textbf{yellow}: second-best.
}
\label{tab:supp_cache_ablation}
\end{table}

\begin{table}[t]
\centering
\footnotesize
\setlength{\tabcolsep}{3pt}
\begin{tabular}{llccc}
\toprule
Metric & Method & Elephant & Dragon & Triceratops \\
\midrule

\multicolumn{5}{l}{\textbf{Full Orbit}} \\

\multirow{2}{*}{PSNR $\uparrow$}
& GEN3C
& \bestscore{18.09} & 15.27 & \bestscore{19.96} \\
& + LiDAR Cache
& 18.04 & \bestscore{15.33} & 19.31 \\

\multirow{2}{*}{MS-SSIM $\uparrow$}
& GEN3C
& 0.441 & 0.383 & \bestscore{0.618} \\
& + LiDAR Cache
& \bestscore{0.470} & \bestscore{0.398} & 0.604 \\

\multirow{2}{*}{LPIPS $\downarrow$}
& GEN3C
& 0.414 & 0.464 & \bestscore{0.460} \\
& + LiDAR Cache
& \bestscore{0.405} & \bestscore{0.458} & 0.476 \\
\midrule

\multicolumn{5}{l}{\textbf{Occluded Half}} \\

\multirow{2}{*}{PSNR $\uparrow$}
& GEN3C
& \bestscore{17.00} & 13.48 & \bestscore{17.45} \\
& + LiDAR Cache
& 16.83 & \bestscore{13.57} & 16.82 \\

\multirow{2}{*}{MS-SSIM $\uparrow$}
& GEN3C
& 0.348 & 0.298 & \bestscore{0.519} \\
& + LiDAR Cache
& \bestscore{0.375} & \bestscore{0.315} & 0.496 \\

\multirow{2}{*}{LPIPS $\downarrow$}
& GEN3C
& \bestscore{0.426} & 0.518 & \bestscore{0.487} \\
& + LiDAR Cache
& 0.428 & \bestscore{0.510} & 0.510 \\
\bottomrule
\end{tabular}

\caption{
\textbf{Effect of LiDAR-derived depth on GEN3C.}
We replace the monocular depth estimates used to construct
GEN3C's 3D cache with our LiDAR-reconstructed metric depth,
evaluating on three single-object scenes with self-occlusions.
Results are reported over the full orbit and the occluded
half (frames 25--75).
LiDAR-derived caching improves MS-SSIM and LPIPS in
several cases, but yields mixed PSNR results.
Because GEN3C does not directly condition generation on
LiDAR depth, improved geometric correspondences alone
provide limited gains.
\textbf{Green}: better result within each method pair.
}
\label{tab:supp_lidar_cache_gen3c}
\end{table}

\vspace{2mm}
\noindent\textbf{Training Efficiency.}
Tab.~\ref{tab:supp_runtime} compares training times averaged across Bunny, Snail, and Cabinet on a single NVIDIA L40S GPU. At the same ray budget of 1,024 rays per iteration for 100,000 iterations, our Gaussian reconstruction is $1.8\times$ faster than PlatoNeRF. Our default LiDAR-only reconstruction takes just 43 minutes on average, compared with 4 hours and 53 minutes for PlatoNeRF. The full pipeline, including video diffusion and RGB distillation, takes 6 hours and 36 minutes on average. Thus, generative refinement adds training cost, bringing the full pipeline to within 1.4× of PlatoNeRF's LiDAR-only training time while additionally producing a textured 3D reconstruction with more accurate geometry.

\begin{table}[t]
\centering
\footnotesize
\setlength{\tabcolsep}{4pt}
\begin{tabular}{lcc}
\toprule
Method & Ray Budget & Time \\
\midrule
\multicolumn{3}{l}{\textbf{LiDAR-only Reconstruction}} \\
PlatoNeRF & $1024 \times 100$k & 4h 53m \\
Ours (matched budget) & $1024 \times 100$k & \textbf{2h 46m} \\
Ours (default) & $4096 \times 35$k & \textbf{43m} \\
\midrule
\multicolumn{3}{l}{\textbf{Full Pipeline}} \\
Ours (ToF + RGB) & -- & 6h 36m \\
\bottomrule
\end{tabular}

\caption{
\textbf{Training efficiency.}
Mean runtimes across Bunny, Snail, and Cabinet on a single
NVIDIA L40S GPU. At the same ray budget
(1,024 rays per iteration, 100k iterations), our
Gaussian reconstruction is $1.8\times$ faster than
PlatoNeRF. Our default LiDAR-only reconstruction
takes 43 minutes, while the full pipeline, including
diffusion generation and RGB distillation, takes
6h 36m.
}
\label{tab:supp_runtime}
\end{table}

\section{Extension to Three-Bounce LiDAR}
\label{sec:three_bounce_lidar}

Although our primary experiments use two-bounce LiDAR, the reconstruction framework can also be applied to three-bounce measurements. We evaluate this extension on three simulated chair scenes (Cognac, Grey, and White) with self-occluded geometry.

\begin{figure}[t]
  \centering
  \includegraphics[width=\linewidth]{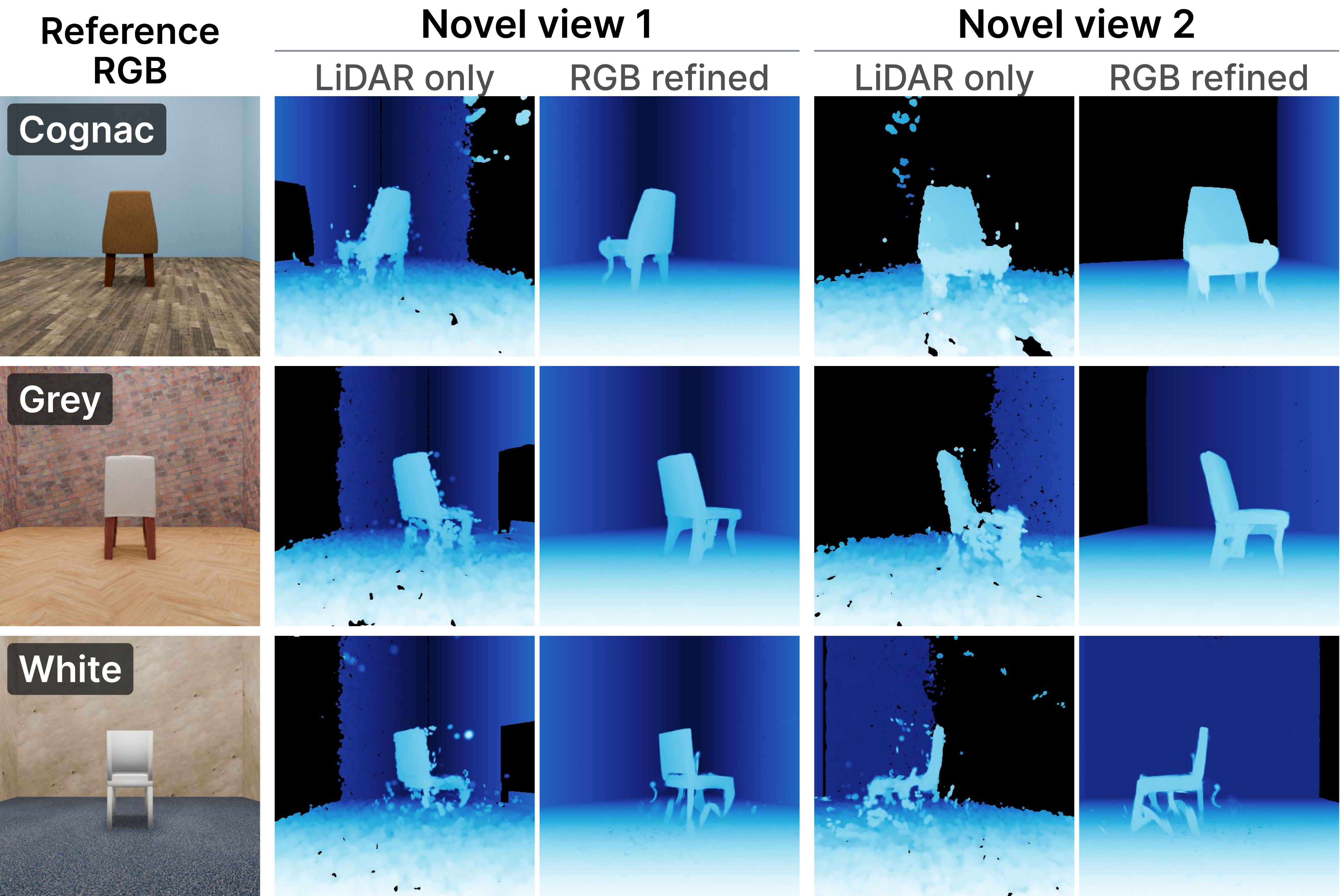}
  \caption{\textbf{Three-bounce LiDAR results.}
  For three unique chairs (Cognac, Grey, White; reference RGB at left), we show depth from two novel views reconstructed from LiDAR alone and after RGB refinement.
  LiDAR-only reconstructions contain floating points and ragged chair geometry, whereas RGB refinement removes the floaters and recovers cleaner chair shapes and room boundaries.}
  \label{fig:3b_geometry}
\end{figure}

As shown in Tab.~\ref{tab:supp_three_bounce}, RGB refinement substantially improves reconstruction accuracy across all three scenes. Over the full orbit, mean depth L1 error decreases from 77.5 to 24.1\,mm on Cognac, 79.9 to 34.6\,mm on Grey, and 85.9 to 41.8\,mm on White. Similar improvements are observed over the occluded half, alongside consistent gains in depth PSNR. Fig.~\ref{fig:3b_geometry} shows that the LiDAR-only reconstructions contain substantial floaters and irregular geometry around the chairs and room boundaries. RGB refinement removes many of these artifacts and recovers more coherent object shapes. These results demonstrate that the generative refinement approach is not restricted to two-bounce LiDAR and can improve geometry reconstructed from other indirect sensing configurations.

\begin{table}[t]
\centering
\footnotesize
\setlength{\tabcolsep}{4pt}
\begin{tabular}{llcccc}
\toprule
& & \multicolumn{2}{c}{\textbf{LiDAR-only}}
& \multicolumn{2}{c}{\textbf{RGB-refined}} \\
\cmidrule(lr){3-4}
\cmidrule(lr){5-6}
Scene & Evaluation
& L1 (mm) $\downarrow$ & PSNR $\uparrow$
& L1 (mm) $\downarrow$ & PSNR $\uparrow$ \\
\midrule

\multirow{2}{*}{Cognac}
& Full orbit
& 77.5 & 27.82
& \bestscore{24.1} & \bestscore{31.71} \\
& Occluded half
& 83.6 & 28.92
& \bestscore{30.9} & \bestscore{30.50} \\
\midrule

\multirow{2}{*}{Grey}
& Full orbit
& 79.9 & 27.48
& \bestscore{34.6} & \bestscore{29.16} \\
& Occluded half
& 103.3 & 27.04
& \bestscore{45.0} & \bestscore{28.20} \\
\midrule

\multirow{2}{*}{White}
& Full orbit
& 85.9 & 26.44
& \bestscore{41.8} & \bestscore{28.44} \\
& Occluded half
& 104.6 & 26.67
& \bestscore{51.3} & \bestscore{27.99} \\
\bottomrule
\end{tabular}

\caption{
\textbf{Generalization to three-bounce LiDAR.}
We evaluate PlatoGRT on three single-object chair scenes
with self-occlusions using three-bounce LiDAR measurements.
We report mean depth L1 error (mm) and PSNR (dB)
over the full evaluation orbit and the occluded half
(frames 25--75).
RGB refinement consistently improves geometric accuracy
over the LiDAR-only reconstruction across all three scenes,
demonstrating that our framework extends beyond
two-bounce LiDAR.
\textbf{Green}: best within each scene and evaluation setting.
}
\label{tab:supp_three_bounce}
\end{table}

\section{GT Reconstruction for Geometric (SB3D Real-Capture)}
\label{sec:gt_geometric_scene}

The SB3D release provides ground-truth depth from the SPAD viewpoint and the dimensions of the geometric primitives in the captured scene. Using these measurements, we recreate the scene geometry at a 1:1 scale in Blender, matching the measured primitive dimensions and their placement relative to the sensor. This reconstructed scene allows us to render ground-truth depth maps from arbitrary viewpoints along the evaluation orbit, rather than being limited to the original SPAD view. We use these depth maps to compute the quantitative full-orbit and occluded-half reconstruction metrics reported for the geometric scene in the main paper.
\end{document}